%% file: arxiv.tex
\documentclass{article} % For LaTeX2e
\usepackage{iclr2027_conference,times}

\input{math_commands.tex}

\usepackage{hyperref}
\usepackage{url}
\usepackage{amsmath,amssymb,amsthm,mathtools}
\usepackage{bm}
\usepackage{bbm}
\usepackage{xcolor}
\usepackage{comment}

\title{Clustering and Trainability Thresholds for Deep Stochastic Transformers}

\title{Clustering And Trainability Thresholds For
Deep Stochastic Transformers}
\author{%
\normalfont
\begin{tabular*}{0.95\textwidth}[t]{@{\extracolsep{\fill}}ll@{}}
\textbf{Matteo Scardala} & \textbf{Andrea Agazzi} \\
Department of Mathematics & IMSV \\
Imperial College London & University of Bern \\
London SW7 2AZ, UK & 3012 Bern, Switzerland \\
\texttt{m.scardala26@imperial.ac.uk} &
\texttt{andrea.agazzi@unibe.ch} \\[1.5em]
\textbf{Marco Romito} & \textbf{Giuseppe Bruno} \\
Department of Mathematics & IMSV \\
University of Pisa & University of Bern \\
56127 Pisa, Italy & 3012 Bern, Switzerland \\
\texttt{marco.romito@unipi.it} &
\texttt{giuseppe.bruno@unibe.ch}
\end{tabular*}%
}

\DeclareMathOperator{\Attn}{Attn}
\newcommand{\Sph}{\mathbb{S}^{d-1}}
\newcommand{\Real}{\mathbb{R}}
\newcommand{\Exp}{\mathbb{E}}
\newcommand{\Prob}{\mathbb{P}}
\newcommand{\Diag}{\Delta_N}

\newcommand{\Lgen}{\mathcal{L}}
\newcommand{\Mman}{\mathcal{M}}
\newcommand{\lb}{\bar{\lambda}_{\mathrm{MLP}}}
\newcommand{\Lstar}{\Lambda^{*}}
\providecommand{\tr}{\mathrm{Tr}}
\providecommand{\Idm}{I_d}
\newtheorem{theorem}{Theorem}
\newtheorem{proposition}[theorem]{Proposition}
\newtheorem{lemma}[theorem]{Lemma}
\newtheorem{corollary}[theorem]{Corollary}
\theoremstyle{definition}
\newtheorem{definition}[theorem]{Definition}

\newtheorem{remark}[theorem]{Remark}
\theoremstyle{plain}

\iclrfinalcopy % Uncomment for camera-ready version, but NOT for submission.
\begin{document}

\maketitle

\begin{abstract}
We study the evolution of spherical token representations under randomly
resampled attention and MLP layers, in a continuous-depth model where all
tokens are driven by the same random fields. Our main result is that the
long-time behavior is decided by the sign of a single explicit quantity.
When this quantity is negative, tokens
started close together collapse to a single cluster with probability
tending to one as their initial diameter tends to zero. When it is
positive, distinct tokens almost
surely do not converge. We
also give a sufficient condition under which the mean squared distance between tokens decays
exponentially in expectation, and synchronization holds almost surely from every initial
configuration. 
We then connect the quantities defining the thresholds to the Lyapunov exponents (the typical rates of separation of trajectories) of the system, and relate these quantities to training through the phenomenon of exploding or vanishing gradients.  
\end{abstract}

\section{Introduction}

The evolution of token representations through a transformer can be studied
as a system of interacting particles, with network depth playing the role
of time \citep{geshkovski2023emergence,geshkovski2025mathematical}. In models
where the tokens are constrained to the sphere, this formulation allows us
to describe how their relative positions change under repeated application
of attention and MLP layers. Of particular interest is the possibility that
all token representations become arbitrarily close as depth increases, leading to simpler representations.
Although
clustering has been established for several pure-attention models
\citep{geshkovski2023emergence}, the addition of MLP layers raises the question
of how clustering (and other key asymptotic properties such as the growth of gradients) depend  on their activation functions and initialization
scales.

In this paper we consider this question for randomly initialized layers whose
parameters are resampled across depth. The homogenized model introduced by
\citet{koubbi2026homogenizedtransformers} describes this setting through a
continuous-depth limit in which the centered attention field becomes a common
noise, meaning that all tokens evolve under the same realization of a random
field. For transformers with post-layer normalization,
\citet{agazzi2026stochasticscalinglimitssynchronization} derive an MLP
common noise in the infinite-width and infinite-depth limits, with fixed
attention parameters contributing a deterministic drift. We combine their
MLP noise with the homogenized attention of
\citet{koubbi2026homogenizedtransformers}, allowing us to study how the relative strength of the two random fields affects token separation.

Our main question is how the interaction between attention and MLP layers
at initialization affects representation collapse and vanishing gradients in deep transformers. To answer it, we study the
exponential rate at which an infinitesimal distance
between tokens changes along a realization of the dynamics, intended as an analytically tractable proxy for a deep transformer. We demonstrate that
attention contributes an explicit quantity to the rate produced
by the MLP, and that the sign of the resulting rate determines a local
clustering criterion.

\subsection{Contributions}
We show that two explicit numbers govern the model at initialization:
\[
\lambda_{\mathrm{MLP}}=\tfrac12\bigl[(d-3)\kappa'(1)-(d-1)\kappa(1)\bigr],
\qquad
\lambda_{\mathrm{ATT}}=-\frac{\sigma_V^2(d-1)}{2d},
\]
where $d$ is the embedding dimension, $\kappa$ is the covariance kernel of
the MLP noise, set by the activation and the initialization variances, and
$\sigma_V$ is the scale of the value matrices. Our main results are the
following.

\begin{itemize}
\item The sign of $\lambda_{\mathrm{MLP}}+\lambda_{\mathrm{ATT}}$ decides
local clustering (Theorem~\ref{thm:main}). If it is negative, tokens that
start close together collapse to a single point with probability tending to
one as their initial diameter vanishes. If it is positive, two distinct
tokens almost surely never converge, from any initial configuration. The
threshold does not depend on the number of tokens.

\item We give an explicit sufficient condition for synchronization from
every initial configuration (Theorem~\ref{thm:global}). Under this
condition, the mean squared distance between tokens decays exponentially in
expectation, and each pairwise distance decays almost surely at rate
$\lambda_{\mathrm{MLP}}+\lambda_{\mathrm{ATT}}$ (Corollary~\ref{cor:expo}).

\item We make explicit the link between token synchronization and Lyapunov
exponents, which is classical in the theory of random dynamical systems
\citep{Baxendale1989,flandoli2017synchronization}. Indeed, we identify
$\lambda_{\mathrm{MLP}}+\lambda_{\mathrm{ATT}}$ with the pathwise exponential
growth rate (Lyapunov exponent) of the input-output Jacobian $J_t:=D\Phi_t(X_0)$
 with respect to a certain subset of perturbations
(Theorem~\ref{thm:jacobian}). We also compute the corresponding rate for all directions and relate it to the vanishing of parameter gradients through the architecture
(Proposition~\ref{prop:training}). 

\end{itemize}
Finally, we present numerical simulations of transformer models that
confirm the theoretical predictions (Section~\ref{sec:numerics}) and connect the thresholds we identify to successful training of the models. More generally,
our analysis illustrates how techniques from stochastic flows can lead to insights on the
 dynamics of token representations (the residual-stream) in deep transformer models.

\subsection{Related work}

Infinite-depth limits of deep architectures were first developed for residual networks via neural ODEs \citep{chen2018neural,marion2024implicit}, alongside analyses aimed at understanding signal propagation \citep{schoenholz2017deep}, predicting trainability from initialization in residual architectures \citep{yang2017mean,hanin2018start}, and transferring hyperparameters across network scales \citep{yang2024tensor,dey2025dont}. Extending this viewpoint to transformers, continuous-depth self-attention has been studied through interacting-particle and mean-field models \cite{sander2022sinkformers, geshkovski2025mathematical}. Early works established clustering and concentration phenomena for deterministic attention dynamics \citep{geshkovski2023emergence,geshkovski2025mathematical}, followed by quantitative results on convergence and metastability \citep{chen2025quantitative,bruno2025emergence,bruno2026multiscale, castin2026unified}, energy landscapes \citet{burger2025analysis}, and low-temperature regimes \citet{alcalde2026quantifying}. 
These works keep the attention dynamics deterministic across depth. 
In our setting the parameters are resampled, so the continuous-depth dynamics is instead a \emph{stochastic} flow.

Random initialization leads to a second line of work, closer to ours. For residual networks, taking the infinite-depth limit at random initialization yields stochastic diffusion as described in \citep{peluchetti2020infinitely}. In transformers, \citet{fedorov2026clustering} show that resampling value matrices can qualitatively change the deterministic clustering picture, including through attraction toward antipodal configurations. \citet{koubbi2026homogenizedtransformers} derive homogenized limits for randomly resampled multi-head attention and study representation collapse in several asymptotic regimes. Depending on the scaling, their limits are deterministic or driven by common noise. \citet{agazzi2026stochasticscalinglimitssynchronization} obtain common noise from randomly initialized MLP blocks, with fixed attention contributing a deterministic drift, and prove synchronization under a coercivity condition on the noise. Our model combines these two stochastic mechanisms while keeping the number of tokens, dimension and temperature fixed. The sign of an explicit pathwise Lyapunov exponent then separates different regimes of local synchronization or gradient decay in the network.

This places the problem in the broader theory of synchronization by common noise and stochastic flows. General criteria for synchronization and singleton random attractors were developed in \citet{flandoli2017synchronization}, with closely related results for isotropic stochastic flows and their Lyapunov exponents \citep{cranston2016weak,baxendale1991,Baxendale1989}. Closer to transformer models, \citet{engel2026rqf} study a spherical random flow generated by random linear maps in which an antipodal symmetry remains, while \citet{shalova2026forcing} shows that additional noise can break this symmetry and restore synchronization. The Lyapunov viewpoint also connects our results to work on signal propagation in transformers. \citet{noci2022signal} relate rank collapse to gradient propagation, and \citet{cowsik2024geometric} derive forward and backward growth exponents at random initialization. Their criteria concern quantities averaged over initialization. Our analysis instead separates pathwise and second-moment growth and isolates the transverse Jacobian directions that control relative token positions.

\section{Setup and notation}\label{sec:setup}

We consider $N\ge2$ initial tokens $X_0^i\in\Sph\subset\Real^d$ for $i \in [N]$,
with $d\ge3$.
Given matrices $\theta=(V,H)$,
we define attention for a configuration $X=(X^1,\ldots,X^N)$ and a
query $x\in\Sph$ by
\begin{equation}\label{eq:attention_measure}
\Attn_\theta[X](x):=
\frac{\sum_{k=1}^N e^{\langle Hx,X^k\rangle}VX^k}
{\sum_{k=1}^N e^{\langle Hx,X^k\rangle}}.
\end{equation}
This is the usual softmax attention, with $H=K^\top Q$ for query and
key matrices $Q,K$. We impose the
initialization law directly on $(V,H)$: their entries are independent,
with $V_{ab}\sim\mathcal N(0,\sigma_V^2/d)$ and
$H_{ab}\sim\mathcal N(0,\sigma_H^2/d)$, where $\sigma_V,\sigma_H\ge0$.
The scale $\sigma_V$ controls the attention amplitude, while $\sigma_H$
controls the scale of the logits. Denote this law by $\rho_*$
on $\Theta:=(\Real^{d\times d})^2$. At layer $\ell$, we sample
$\theta_\ell\sim\rho_*$ and write $\Attn_\ell:=\Attn_{\theta_\ell}$.

For the MLP block, let $\varphi:\Real\to\Real$ be a Lipschitz activation,
applied coordinatewise, and let $m\ge1$ be the hidden width. We use
matrices $U_\ell\in\Real^{m\times d}$ and $A_\ell\in\Real^{d\times m}$,
with biases $b_\ell\in\Real^m$ and $c_\ell\in\Real^d$, and define
\begin{equation}\label{eq:finite_mlp}
G_\ell^m(x):=\frac1{\sqrt m}A_\ell
\varphi\!\left(\frac1{\sqrt d}U_\ell x+b_\ell\right)+c_\ell.
\end{equation}
The entries of $U_\ell$ and $A_\ell$ are independent standard Gaussians,
and the bias entries are independent centered Gaussians with variances
$\sigma_b^2$ and $\sigma_c^2$, respectively, for fixed
$\sigma_b,\sigma_c\ge0$. All parameters are mutually
independent, shared by all tokens, and sampled independently across layers
and between the attention and MLP blocks. Both maps are therefore centered.

For $x,y\in\Sph$, the MLP covariance is independent of $m$ and satisfies
$\Exp[G_\ell^m(x)G_\ell^m(y)^\top]=\kappa(\langle x,y\rangle)\Idm$.
For independent $u\sim\mathcal N(0,\Idm)$ and
$b\sim\mathcal N(0,\sigma_b^2)$, it is given by
\[
\kappa(\langle x,y\rangle)
=\Exp\!\left[
\varphi\!\left(\frac{\langle u,x\rangle}{\sqrt d}+b\right)
\varphi\!\left(\frac{\langle u,y\rangle}{\sqrt d}+b\right)
\right]+\sigma_c^2.
\]

We use RMS normalization $d^{-1/2}$ and no numerical
offset, so $\mathsf{RMSNorm}(z):=z/\|z\|$ for $z\ne0$.
This convention keeps the tokens on $\Sph$.
Hence, for a network of depth $L$, setting a timestep $\Delta t := T/L$ for a $T > 0$, the updates of each block are:
\begin{equation}\label{eq:discrete_transformer}
\begin{cases}
Y_\ell^i=\mathsf{RMSNorm}\!\left(X_\ell^i+
\sqrt{\Delta t}\,\Attn_\ell[X_\ell](X_\ell^i)\right),\\
X_{\ell+1}^i=\mathsf{RMSNorm}\!\left(Y_\ell^i+
\sqrt{\Delta t}\,G_\ell^m(Y_\ell^i)\right),
\end{cases}
\qquad \ell=0,\ldots,L-1.
\end{equation}

We now pass to continuous depth and infinite MLP width, keeping $N$ and $d$ fixed. For fixed $T$, the factor $\sqrt{\Delta t}$
in both the attention and MLP blocks matches the residual
scaling prescribed by Depth-$\mu$P \citep{yang2024tensor}.
The scaling limit is studied by
\citet{koubbi2026homogenizedtransformers} for the attention block and
by \citet{agazzi2026stochasticscalinglimitssynchronization} for the
MLP construction above, including its infinite-width limit.
We combine the two limiting noise terms in the system below.
The MLP contribution is described by a centered Gaussian  random field
$B_t(x)$ with values in \(\mathbb{R}^d\)\footnote{we can write the Karhunen-Loève expansion (\citet{rasmussen2006gaussian}) of the Gaussian field \(B_t(x)\) (and, correspondingly, of its differential) in the spatial variable as
\[B_t(x)=\underset{k=1}{\overset{\infty}{\sum}}\sigma_k(x)B_t^k,\]
where \(\{B^k\}_{k\in \mathbb{N}}\) is a collection of independent standard Brownian motions, while \(\{\sigma_k(x)\}_{k\in \mathbb{N}}\) is an orthogonal basis of eigenfunctions of the Volterra operator associated with the kernel \(\kappa\) (more details in Appendix~\ref{app:generator})} and covariance
\begin{equation}\label{eq:mlp_brownian_field}
\Exp[B_t(x)B_s(y)^\top]
=(t\wedge s)\kappa(\langle x,y\rangle)\Idm.
\end{equation}
In particular, for each fixed $x$, $t\mapsto B_t(x)$ is a $d$-dimensional Brownian
motion, and the increments at two points $x,y$ are correlated through
$\kappa(\langle x,y\rangle)$.
For the continuous-time analysis we keep the kernel $\kappa$ of the MLP above and we assume in addition that $\kappa\in C^2([-1,1])$.

For the attention contribution, we introduce a cylindrical Wiener process
$W$ on $L^2(\rho_*)$, independent of $B$.
Let $P_x:=\Idm-xx^\top$ be the tangent projection at
$x\in\Sph$.

With this notation, the continuous-depth model studied in this paper is
the It\^o system: 
\begin{equation}\label{eq:hom}
\begin{aligned}
dX_t^i={}&P_{X_t^i}
\int_\Theta\Attn_\theta[X_t](X_t^i)W(d\theta,dt)
+P_{X_t^i}\,dB_t(X_t^i)\\
&-\frac12X_t^i\left[
\int_\Theta\|P_{X_t^i}\Attn_\theta[X_t](X_t^i)\|^2
\rho_*(d\theta)+(d-1)\kappa(1)\right]dt,
\qquad X_{t=0}=X_0.
\end{aligned}
\end{equation}
The latter equation combines the Attention dynamics in large depth described by 
\citet{koubbi2026homogenizedtransformers} in Equation~2.5 with the terms that come from the MLP update of Equation 1.8 in \citet{agazzi2026stochasticscalinglimitssynchronization}, namely the projected Gaussian Field \(P_{X_t^i}dB_t(X_t^i)\) and the It\^o correction \(-1/2 (d-1)\kappa(1) X_t^i dt \). The combination of the two models is justified in Remark 2.1 of \citet{koubbi2026homogenizedtransformers} and by the fact that the samples of the Attention and MLP parameters are independent.
Both noises in \eqref{eq:hom} are common to all tokens, as are the parameters in each
discrete layer. In other words, all tokens are driven by the same realization of the random field that arises from sampling the parameters. The radial drift comes from normalization and keeps
the tokens on $\Sph$.

To measure the separation of tokens on the configuration space
$\Mman:=(\Sph)^N$, define their overlaps and deficits by
\[
\rho_{ij}(X):=\langle X^i,X^j\rangle,\qquad
u_{ij}(X):=1-\rho_{ij}(X)=\tfrac12\|X^i-X^j\|^2.
\]
Furthermore, defining the largest deficit $M(X):=\max_{i\ne j}u_{ij}(X)$, synchronization means that $M(X_t)\to0$, or equivalently that the
configuration approaches
$\Diag:=\{X\in\Mman:X^1=\cdots=X^N\}$.
The drift of a scalar function of the configuration along
\eqref{eq:hom} is given by the generator $\Lgen$ of the process, and the
size of its fluctuations by the carr\'e du champ $\Gamma$.
Appendix~\ref{app:generator} recalls the definitions of both these objects and computes them for the system at hand.

\section{Main results}\label{sec:main}

\label{sec:lyapunov-introduction}
Before stating the main result, we present a heuristic argument to find the exponent that describes the asymptotic dynamics near a synchronized state. Note that  at initialization the same random maps are applied to every token, so two
tokens that coincide at some depth remain equal at every later depth, and
the synchronized configurations $\Diag$ are invariant. 

Let $z_0:=X_0^i-X_0^j$ denote the difference between two tokens started an
infinitesimal distance apart, with $z_0\ne0$. We write $z_t$ for its
evolution under the linearization of \eqref{eq:hom} along $\Diag$, with
the realization of the noises held fixed.
 
Two constants govern the evolution of \(z_t\) and hence the main result. The first is produced by the MLP (that is at $\sigma_V=0$) and depends on the activation function and the
initialization variances only through the covariance kernel $\kappa$, as
computed by \citet{agazzi2026stochasticscalinglimitssynchronization},
\begin{equation}\label{eq:lam1}
\lambda_{\mathrm{MLP}}
:=\tfrac12\bigl[(d-3)\kappa'(1)-(d-1)\kappa(1)\bigr].
\end{equation}
Negative values of $\lambda_{\mathrm{MLP}}$ correspond to local
contraction and positive values to local expansion. The second is produced by the attention,
\begin{equation}\label{eq:A}
\lambda_{\mathrm{ATT}}:=-\frac{\sigma_V^2(d-1)}{2d}.
\end{equation}
and is always nonpositive.
 
To gain some intuition, writing $\sigma^2:=\kappa(1)+\kappa'(1)+\sigma_V^2/d$, consider the case where the length $\|z_t\|$ is a geometric Brownian motion,
\[
d\|z_t\|
=\bigl(\lambda_{\mathrm{MLP}}+\lambda_{\mathrm{ATT}}
+\tfrac12\sigma^2\bigr)\|z_t\|\,dt+\sigma\|z_t\|\,dB_t,
\qquad\text{so}\qquad
\|z_t\|=\|z_0\|\,
e^{(\lambda_{\mathrm{MLP}}+\lambda_{\mathrm{ATT}})t+\sigma B_t},
\]
where $B$ is a standard real Brownian motion. Since $B_t/t\to0$ almost
surely, the separation has the exponential growth rate
\begin{equation}\label{eq:linearized-rate-decomposition}
\lim_{t\to\infty}\frac1t\log\frac{\|z_t\|}{\|z_0\|}
=\lambda_{\mathrm{MLP}}+\lambda_{\mathrm{ATT}}
\qquad\text{almost surely}.
\end{equation}
So, in this linearized regime, the two blocks compete through the
sign of $\lambda_{\mathrm{MLP}}+\lambda_{\mathrm{ATT}}$.
 
The next theorem shows that the sign of this exponent also controls the
nonlinear dynamics, for configurations that start close to $\Diag$.

\begin{theorem}\label{thm:main} 
Let $d\ge3$, and let $\lambda_{\mathrm{MLP}}$ and $\lambda_{\mathrm{ATT}}$
be as in \eqref{eq:lam1} and \eqref{eq:A}, respectively.
\begin{enumerate}
\item[(i)] Suppose $\lambda_{\mathrm{MLP}}+\lambda_{\mathrm{ATT}}>0$.
For every initial configuration $X_0$ and every pair $i\ne j$ with
$u_{ij}(X_0)>0$,
\[
\Prob_{X_0}\bigl(u_{ij}(X_t)\to0\ \text{as }t\to\infty\bigr)=0.
\]
\item[(ii)] Suppose $\lambda_{\mathrm{MLP}}+\lambda_{\mathrm{ATT}}<0$.
For every $\varepsilon\in(0,1)$, there exists $\delta>0$ such that,
for every initial configuration $X_0$ satisfying
$\max_{i,j}u_{ij}(X_0)<\delta$,
\[
\Prob_{X_0}\bigl(
\lim_{t\to\infty}\max_{i,j} u_{ij}(X_t)=0 
\bigr)\ge1-\varepsilon.
\]
\end{enumerate}
\end{theorem}
\begin{remark}
The radius $\delta$ in part (ii) may depend on $\varepsilon$ and the
fixed model parameters, including $N$.
\end{remark}
\begin{remark}
    As a direct consequence of Theorem~\ref{thm:main}, if $\lambda_{\mathrm{MLP}}+\lambda_{\mathrm{ATT}}>0$ a configuration of distinct tokens that start sufficiently close to one another
has zero probability of synchronizing. On the other hand, if $\lambda_{\mathrm{MLP}}+\lambda_{\mathrm{ATT}}<0$  the probability of synchronization is positive and tends to one as the initial
token diameter tends to zero.
\end{remark}

\paragraph{Proof sketch.}
The idea of the proof is to show that (the sum of) \(u_{ij}^p\) is a non-negative supermartingale for an appropriate \(p\in \mathbb{R}\setminus \{0\}\) ($p > 0$ for $\lambda_{\mathrm{MLP}}+\lambda_{\mathrm{ATT}}<0$ and $p < 0$ for $\lambda_{\mathrm{MLP}}+\lambda_{\mathrm{ATT}}>0$), combined with Doob's maximal inequality. We consider the two cases separately:

\emph{Case $\lambda_{\mathrm{MLP}}+\lambda_{\mathrm{ATT}}<0$.}
Near $\Diag$, Lemma~\ref{lem:pairwise} linearizes the drift
and the quadratic variation of each deficit: for sufficiently small \(\delta>0\) on $\mathcal U_\delta:=\{X\in\Mman:M(X)<\delta\}$ for every pair $i\ne j$,
\begin{equation}\label{eq:lin_sketch}
\Lgen u_{ij}\approx-\Lstar u_{ij},
\qquad
\Gamma(u_{ij},u_{ij})\approx\Sigma\,u_{ij}^2,
\end{equation}
where  the constants $\Lstar$ and $\Sigma>0$ are given in \eqref{eq:constants}
and satisfy $-\Lstar-\frac12\Sigma=2(\lambda_{\mathrm{MLP}}+\lambda_{\mathrm{ATT}})$
(Proposition~\ref{prop:closed}). Inserting \eqref{eq:lin_sketch} in It\^o's
formula with $p\in(0,1)$ gives
\begin{equation}\label{eq:ineq_sketch_proof}
\Lgen\bigl(u_{ij}^p\bigr)
\approx p\,u_{ij}^p\Bigl(2(\lambda_{\mathrm{MLP}}+\lambda_{\mathrm{ATT}})
+\tfrac{p}{2}\Sigma\Bigr).
\end{equation}
Choosing $p$ so small that $\frac p2\Sigma\le-(\lambda_{\mathrm{MLP}}+\lambda_{\mathrm{ATT}})$, the bracket in \eqref{eq:ineq_sketch_proof} is at most
$\lambda_{\mathrm{MLP}}+\lambda_{\mathrm{ATT}}<0$ , and summing over pairs yields
$\Lgen V_p\le-c_0V_p$ on $\mathcal U_\delta$, with
$c_0>0$
(Lemma~\ref{lem:localdiss}), where
\(V_p(X):=\sum_{i<j}u_{ij}(X)^p.\)
 As a consequence, on \(\mathcal{U}_\delta\) \(V_p(X_t)\) is a non-negative supermartingale, thus it vanishes at zero almost surely for \(t\rightarrow\infty\). Estimating the probability that \(X_t\) does not exit from \(\mathcal{U}_\delta\) with Doob's maximal inequality we may conclude.  The full proof is given in
Appendix~\ref{app:local-clustering}.
 
\emph{Case $\lambda_{\mathrm{MLP}}+\lambda_{\mathrm{ATT}}>0$.}  We fix a pair $i\ne j$ with $u:=u_{ij}(X_0)>0$, and work directly with the
exact formulas of Lemma~\ref{lem:genoverlap}.   It\^o's formula with \(p=-q, q>0\) reads
\[
\Lgen\bigl(u^{-q}\bigr)=q\,u^{-q}\Bigl(-\Lgen\log u+\frac q2\,\frac{\Gamma(u,u)}{u^2}\Bigr).
\]
As showed in Appendix~\ref{app:local_rep}, 
\(
\Lgen\log u\ge2(\lambda_{\mathrm{MLP}}+\lambda_{\mathrm{ATT}})-C\,u
\) for small \(u>0
\)
and we may chose $q>0$ and $\delta>0$ such that
$\Lgen(u^{-q})\le-q(\lambda_{\mathrm{MLP}}+\lambda_{\mathrm{ATT}})\,u^{-q}$ on
$\{0<u<\delta\}$. Assume $0<u(X_0)\leq \delta$ (else wait until the first time this occurs). For $0<\varepsilon<u(X_0)$, the process
$u(X_t)^{-q}$, stopped when $u(X_t)$ reaches $\varepsilon$ or $\delta$, is a
nonnegative supermartingale, and optional stopping gives
\[
\Prob_{X_0}\bigl(u(X_t)\text{ reaches }\varepsilon\text{ before }\delta\bigr)
\le\Bigl(\frac{\varepsilon}{u(X_0)}\Bigr)^q .
\]
Letting $\varepsilon\downarrow0$, the deficit $u$ cannot tend to zero without leaving
$\{u<\delta\}$. By Lemma~\ref{lem:noncollision} $u(X_t) > 0$ for all $t> 0$, so convergence would keep $0<u(X_t)<\delta$ for all $t\ge n$ for some integer $n$. Applying the Markov property at each such fixed time and taking a countable union proves the claim.

Theorem~\ref{thm:main} gives no control once the tokens are far apart. A
global counterpart holds under a stronger explicit condition (see Theorem~\ref{thm:global} below). Before stating this result, we introduce the quantity
\begin{equation}\label{eq:lbarmain}
\lb:=(d-1)\kappa'(1)-(d-3)\kappa(1)
\end{equation}
which is the growth coefficient of the expected deficit under the MLP alone, as detailed in \citet{agazzi2026stochasticscalinglimitssynchronization}. The following relation between \(\lb\) and \(\lambda_{\mathrm{MLP}}\) holds
\begin{equation}\label{eq:ito}
2\lambda_{\mathrm{MLP}}=\lb-2\bigl(\kappa(1)+\kappa'(1)\bigr).
\end{equation}
Moreover, let $\rho(X):=N^{-2}\sum_{i,j}\rho_{ij}(X)$
denote the mean overlap. The mean deficit
$1-\rho(X)=N^{-2}\sum_{i,j}u_{ij}(X)$ is nonnegative and vanishes
exactly on $\Diag$.
\begin{theorem}\label{thm:global}
Let $d\ge3$ and suppose
\(
c:=-\lb+2\lambda_{\mathrm{ATT}}\Exp_H\|H\|^2_{\mathrm{op}}>0.
\)
Then for every $X_0\in\Mman$,
\[
\Exp[1-\rho(X_t)]\le e^{-ct}\bigl(1-\rho(X_0)\bigr),
\]
so $\rho(X_t)\to1$ in $L^1$, in probability, and almost surely.
\end{theorem}
\begin{remark}\label{rem:gaussianH}
For the Gaussian initialization in Section~\ref{sec:setup},
$\Exp_H\|H\|_{\mathrm{op}}^2\le d\sigma_H^2$, so it suffices to assume
$-\lb>-2d\lambda_{\mathrm{ATT}}\sigma_H^2
=(d-1)\sigma_V^2\sigma_H^2$.
\end{remark}
In addition, the following result establishes that under the same hypothesis of Theorem~\ref{thm:global} the almost sure convergence has an exponential rate.
\begin{corollary}\label{cor:expo}
    Under the assumptions of Theorem~\ref{thm:global}, for every pair $i\ne j$ with $X_0^i\ne X_0^j$,
$0<\gamma<-2(\lambda_{\mathrm{MLP}}+\lambda_{\mathrm{ATT}})$,
\[
e^{\gamma t}\bigl(1-\rho_{ij}(X_t)\bigr)\longrightarrow0
\qquad\text{almost surely}.
\]
\end{corollary}

Both Theorem~\ref{thm:global} and Corollary~\ref{cor:expo} are proved in Appendix~\ref{app:global}

\begin{remark}\label{rem}
The sufficient condition $c>0$ in Theorem~\ref{thm:global} is not
necessary for global synchronization. For example, without attention ($\sigma_V = 0$),
a linear MLP with kernel $\kappa(r)=ar+b$, $a,b>0$, synchronizes almost
surely from every initial configuration
\citep[Theorem~3.4]{shalova2026forcing}, although
$c=(d-3)b-2a$ can be nonpositive.
Nevertheless, the existence of a gap between these necessary and sufficient thresholds is natural, as local synchronization established by
Theorem~\ref{thm:main}(ii) need not extend to arbitrary initial
configurations. Indeed, removing the bias ($b=0$) gives
$\lambda_{\mathrm{MLP}}=-a<0$, but tokens initially near two antipodal
points approach two distinct clusters with high probability
(Lemma~\ref{lem:twoclusters} in Appendix~\ref{app:fail_glob};
see also \citealp{engel2026rqf}).
Such systems satisfy neither the global sufficient condition of
Theorem~\ref{thm:global} nor the positive-exponent hypothesis of
Theorem~\ref{thm:main}(i), illustrating that the asymptotic dynamical landscape between these two thresholds can be quite rich.
\end{remark}

\section{Thresholds as Lyapunov exponents}\label{sec:jacobian}

In this section we show that the parameter \(\lambda_{\mathrm{MLP}}+\lambda_{\mathrm{ATT}}\) in Section~\ref{sec:main} is not only a synchronization threshold, but it controls the local exponential rate of the distance between two trajectories of the same dynamics with perturbed initial condition. In the language of Dynamical Systems, we refer to these exponents as Lyapunov exponents. We explain what this means, compute the exponents of the
model, use them to compare our criteria with those in the
literature, and to draw a connection with training.
\citet{Baxendale1989} gives the general theory, partially summarized in Appendix~\ref{s:random}.

Sampling the parameters once produces a flow $\Phi_t$ of the
configuration space, sending an input $X_0$ to its representation
$X_t=\Phi_t(X_0)$ at depth $t$. Since \eqref{eq:hom} has sufficiently regular
coefficients on a compact space, each $\Phi_t$ is a $C^1$ map
(Appendix~\ref{app:generator}). An infinitesimal perturbation $w_0$ of
the input changes the output, to first order, by $D\Phi_t(X_0)w_0$,
where $D\Phi_t(X_0)$ is the input-output Jacobian, the object that
backpropagation transports. Lyapunov exponents are the growth rates of this perturbation.

\begin{definition}\label{def:lyapunov}
Fix a realization of the parameters. For an initial configuration
$X_0\in\mathcal{M}$ and a nonzero infinitesimal perturbation $w_0\in T_{X_0}\mathcal{M}$
 of $X_0$, the \emph{Lyapunov exponent} in the direction $w_0$ is
$\lambda(X_0,w_0):=\lim_{t\to\infty}t^{-1}\log\big(\|D\Phi_t(X_0)w_0\|/\|w_0\|\big)$,
whenever the limit exists.
\end{definition}

On average, a perturbation is thus amplified by $e^{\lambda\Delta t}$ per layer.
Growth under repeated random maps is multiplicative, so the natural
average is $t^{-1}\log$. Surprisingly, although the flow is random the limit is
not: by the multiplicative ergodic theorem, in the form proved by
\citet{Baxendale1989} for stochastic flows on compact manifolds, the
limit exists almost surely under an ergodic measure and takes at most
$\dim\Mman$ deterministic values, the direction $w_0$ selecting one of
them. Two draws of the parameters therefore give different flows with
the same exponents, which is what allows us to speak of the rate of a
random model. Precisely, let $A=(A_t)_{t\ge0}$ be a matrix cocycle \footnote{Given an autonomous dynamical system \(X\) with values in \(E\), a cocycle is a family of random linear
maps \(A=(A^x_t)_{t\ge 0, x\in E}\) such that \(A^x_0\) is the identity matrix for every \(x\in E\) and for any \(t,s\ge 0, X_0\in E\) \(A^{X_0}_{t+s}=A^{X(t)}_s A_t^{X_0}\). In our work we omit the superscript \(x\). }. 
We compare
\begin{equation}\label{eq:twoexponents}
  \lambda(A):=\lim_{t\to\infty}\frac1t\log\|A_t\|,
  \qquad
  \bar\lambda(A):=\lim_{t\to\infty}\frac1t\log\mathbb{E}\|A_t\|_F^2,
\end{equation}
whenever the limits exist, where $\|\cdot\|$ is the operator norm and
$\|\cdot\|_F$ the Frobenius norm. Because the logarithm is taken before averaging over the parameters, $\lambda(A)$ is
the growth rate observed in one fixed draw of the parameters, that is, in a single
network.
Following the terminology of disordered systems, we call such rate
\emph{quenched}. On the other hand, \(\bar\lambda(A)\) is calculated by 
averaging over the parameters first and then taking the logarithm. We call such
rate \emph{annealed}. The quenched rate $\lambda(A)$ is the top
Lyapunov exponent. The annealed rate $\bar\lambda(A)$ is the growth rate of a
second moment, averaged over initializations.

The rates also depend on the direction of the perturbation. At
$X=(x,\dots,x)\in\Diag$, a tangent perturbation $w=(w^1,\dots,w^N)$
splits as
\[
w=w^\parallel+w^\perp,
\qquad
w^\parallel:=(\bar w,\dots,\bar w),
\qquad
w^\perp:=(w^1-\bar w,\dots,w^N-\bar w),
\qquad
\bar w:=\frac1N\sum_{i=1}^Nw^i .
\]
The longitudinal part $w^\parallel$ moves all tokens together. The
 transverse part $w^\perp$ has zero sum and therefore corresponds to perturbations that leave the barycenter/center of mass of the particles fixed. Along $\Diag$, the Jacobian (cocycle) $J_t:=D\Phi_t(X_0)$ preserves the
longitudinal and transverse tangent spaces, mapping each perturbation at $X_0$
into its counterpart at $X_t$. We denote the corresponding
restrictions by $J_t^\parallel$ and $J_t^\perp$.

\begin{theorem}\label{thm:jacobian}
Let $X_0\in\Diag$. The quenched limits \(\lambda(J^\perp)\) and \(\lambda(J)\)  in \eqref{eq:twoexponents} exist
almost surely, are deterministic, and are given by
\[
\lambda(J^\perp)=\lambda_{\mathrm{MLP}}+\lambda_{\mathrm{ATT}},
\qquad
\lambda(J)=\lambda(J^\parallel)
=\lambda_{\mathrm{MLP}}+\frac{2}{d-1}\lambda_{\mathrm{ATT}} .
\]
The annealed limits $\bar \lambda(J^\perp)$ and $\bar\lambda(J)$ in \eqref{eq:twoexponents} exist and are given by
\[
\bar\lambda(J^\perp)=\lb+\frac{2(d-3)}{d-1}\lambda_{\mathrm{ATT}},
\qquad
\bar\lambda(J)=\bar\lambda(J^\parallel)
=\lb-\frac{4}{d-1}\lambda_{\mathrm{ATT}} .
\]
All four rates are unchanged when each Jacobian is replaced by its
transpose.
\end{theorem}

The proof is given in Appendix~\ref{app:jacobian}. The quenched
transverse exponent is the threshold of Theorem~\ref{thm:main}, namely
\(\lambda_{\mathrm{MLP}}+\lambda_{\mathrm{ATT}}\).
The two quenched exponents differ by
\begin{equation}\label{eq:quenchedgap}
\lambda(J^\parallel)-\lambda(J^\perp)
=-\frac{d-3}{d-1}\,\lambda_{\mathrm{ATT}}\ \ge0 ,
\end{equation}
so attention contracts token differences more than their common motion,
and the full Jacobian inherits the longitudinal rate: a quantity built
from the whole Jacobian does not in general detect the contraction that decides
clustering.

We note that, since $\kappa(1) + \kappa'(1)>0$, the formulas in
Theorem~\ref{thm:jacobian} imply
\begin{equation}\label{eq:quenchedannealed}
\bar\lambda(J^\perp)=2\lambda(J^\perp)+\tfrac12\Sigma,
\qquad \text{where}\qquad 
\Sigma:=4\bigl(\kappa(1)+\kappa'(1)\bigr)+\frac{4\sigma_V^2}{d}>0,
\end{equation} with an analogous formula holding for $J^\parallel$.
The gap $
\label{eq:a-gap}\bar\lambda(J^\perp)-2\lambda(J^\perp)=\Sigma/2 > 0
$
in
\eqref{eq:quenchedannealed} can be interpreted as a variance term
(or, in the language of stochastic calculus, an It\^o correction term)
arising from the common noise and the
second moment in the definition of the annealed exponent.
As a consequence of this inequality\footnote{whose non-strict form also follows
from Jensen's inequality, though without an explicit quantification of
the gap} the negativity of the annealed exponent
$\bar\lambda(J^\perp)$ (annealed decay) implies pathwise decay, and
therefore the conclusions of Theorem~\ref{thm:main}(ii) hold.
We further note that this stronger condition is closely connected
with Theorem~\ref{thm:global}: whenever $\sigma_V^2=0$
(and hence $\lambda_{\mathrm{ATT}}=0$), its global synchronization
condition coincides with negativity of
$\lb=\bar\lambda(J^\perp)$, as in the $L^1$ synchronization result of
\citet{agazzi2026stochasticscalinglimitssynchronization}.

The distinction between annealed and quenched exponents also separates our results from those of
\citet[Sections~3.3--3.4]{cowsik2024geometric}, whose angle and gradient
exponents correspond in our model to $\bar\lambda(J^\perp)$ and
$\bar\lambda(J)$ respectively: both are annealed, and the second is built from the
full Jacobian. Our results quantify the gap between annealed and
quenched exponents in the model at hand
(\eqref{eq:quenchedannealed}) and show that the pathwise clustering
threshold differs, in general, from the annealed threshold they
identify.

The longitudinal exponent also connects our results to training. Indeed, consider a residual block at an
early depth $s$ with parameters
$\vartheta\in\Real^q$ and a synchronized state $X_s$ of the residual stream. 
Writing $J_{t,s}$ for the Jacobian from depth $s$ to
depth $t$, the chain rule gives, for the gradient of the training loss
$\mathcal R\in C^1(\Mman)$ (depending on the output $X_t)$,
\[
\nabla_\vartheta\mathcal R(X_t)=D_\vartheta X_s(\vartheta)^\top\bigl(J_{t,s}^\parallel\bigr)^\top\nabla\mathcal R(X_t)^\parallel,
\qquad
\|\nabla_\vartheta\mathcal R(X_t)\|
\le\|D_\vartheta X_s(\vartheta)\|\,\|J_{t,s}^\parallel\|\,\|\nabla\mathcal R(X_t)\| .
\]
As a consequence of the above bound, the
parameter gradient of this block vanishes exponentially, almost surely
as $t\to\infty$ with $s$ fixed, whenever $\lambda(J^\parallel)<0$, leading to a vanishing gradient problem. This result is formalized in Proposition~\ref{prop:training}, in Appendix~\ref{app:jacobian}. We finally note that by
\eqref{eq:quenchedgap}, for $d>3$ there exists a hyperparameter range where
$\lambda(J^\perp)<0<\lambda(J^\parallel)$, i.e., where token differences
locally contract while common perturbations grow. We expect this regime to be beneficial for training, as it is compatible
with both the development of simple, clustered representations of the input context
through depth while retaining the sensitivity of these clusters to
parameter changes.

\section{Numerical experiments}\label{sec:numerics}

\begin{figure}[t]
\centering
\includegraphics[width=\linewidth]{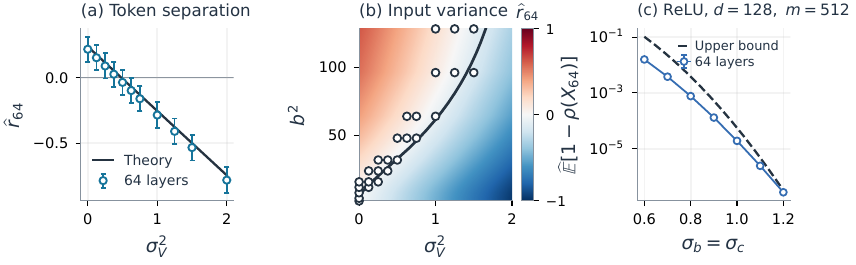}
\caption{Local separation and global contraction after $L=64$ layers.
(a)~Measured separation rate $\widehat r_{64}$ (points) and theoretical
rate $\lambda_{\mathrm{MLP}}+\lambda_{\mathrm{ATT}}$ (solid line) versus
$\sigma_V^2$.
(b)~$\widehat r_{64}$ on a grid of $(\sigma_V^2,b^2)$, where the black
curve marks $\lambda_{\mathrm{MLP}}+\lambda_{\mathrm{ATT}}=0$ and
circles mark settings whose $95\%$ confidence interval contains zero.
(c)~Measured mean deficit $\Exp[1-\rho(X_{64})]$ versus the theoretical upper bound.}
\label{fig:numeric-local}
\end{figure}

\begin{figure}[t]
\centering
\includegraphics[width=\linewidth]{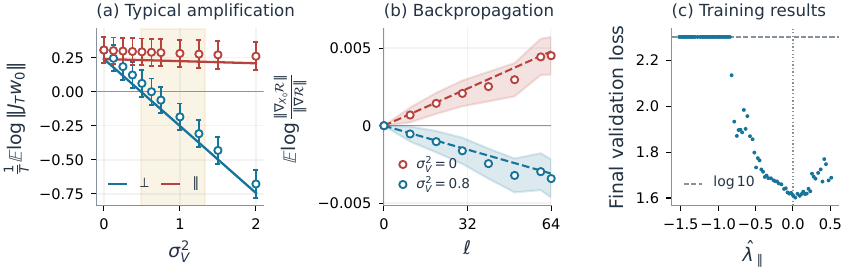}
\caption{
(a)~Measured Jacobian amplification
(points) and predicted exponents (lines) for transverse ($w_0^\perp$)
and longitudinal ($w_0^\parallel$) perturbations.
(b)~ Gradient amplification (Eq. \ref{eq:numeric-backprop})
across layers (points) compared with the prediction
$\lambda(J^\perp)\ell\Delta t$ (dashed).
(c)~CIFAR-10 validation cross-entropy after $20$ epochs versus
${\hat\lambda}_\parallel$ at initialization across $80$ configurations. The dotted
line is ${\hat\lambda}_\parallel=0$ while the dashed line is the
uniform-prediction loss.}
\label{fig:numeric-jacobian}
\end{figure}

\begin{figure}[t]
\centering
\includegraphics[width=0.9\linewidth]{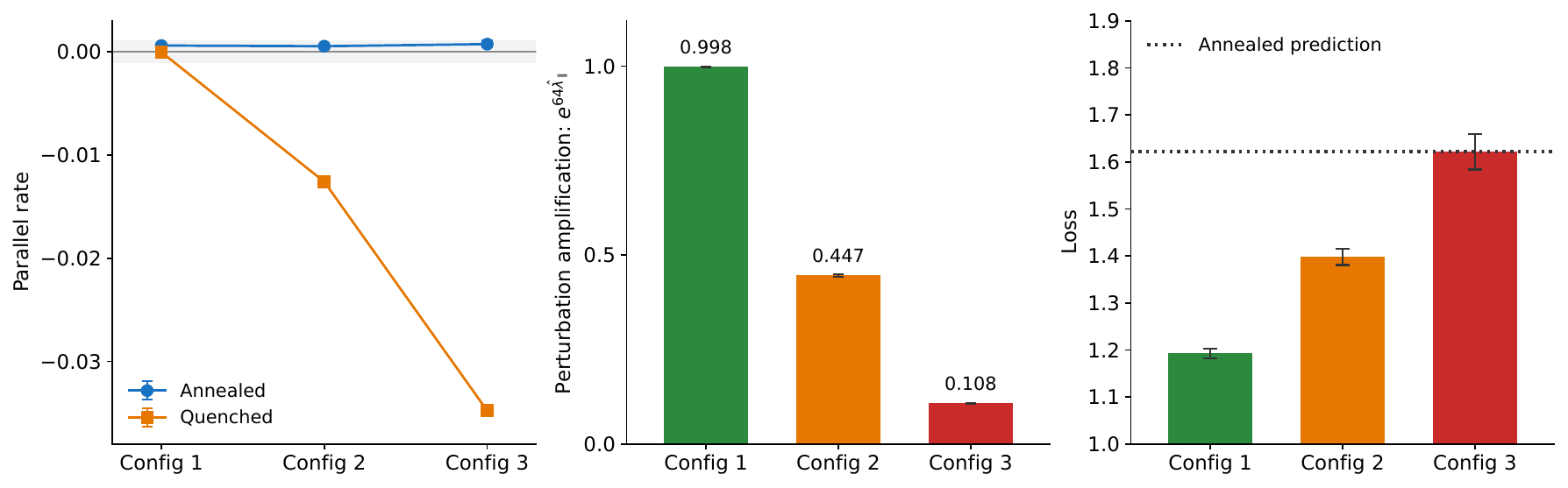}
\caption{Quenched and annealed longitudinal rates across
three initializations (left), perturbations amplification
 through $64$ layers (middle), and final validation
cross-entropy after $20$ epochs (right).}
\label{fig:numeric-annealed-training}
\end{figure}

We simulate the discrete transformer of \eqref{eq:discrete_transformer}
to evaluate on finite-depth architectures (typically $L = 64$ layers) our asymptotic thresholds for token separation and gradient
propagation at initialization, and we then examine how these
initialization rates relate to training on CIFAR-10. Throughout,
expectations are estimated by empirical averages over independent
network realizations.\\[2pt]
{\bf Local separation.}
We first verify the local threshold of Theorem~\ref{thm:main} on a
$64$-layer transformer with $d=64$, $m=256$, $T=L\Delta t=0.02$, and activation $\varphi(z)=a\,\mathrm{GELU}(bz)$ (default scales
$a^2=1$, $b^2=32$, $\sigma_V^2=0.5$, and $\sigma_H^2=1$). Starting from
four nearby tokens $X_0^i=e_1+10^{-5}e_{i+1}$ ($i=1,\dots,4$), we
measure the empirical separation rate over $8192$ networks,
\begin{equation}\label{eq:numeric-separation}
\widehat r_{64}
:=\Exp\!\left[\frac{1}{2T}\log\frac{u_{12}(X_{64})}{u_{12}(X_0)}\right]
=\Exp\!\left[\frac{1}{T}\log\frac{\|X_{64}^1-X_{64}^2\|}{\|X_0^1-X_0^2\|}\right].
\end{equation}
Figure~\ref{fig:numeric-local}(a) compares $\widehat r_{64}$ with the
theoretical rate $\lambda_{\mathrm{MLP}}+\lambda_{\mathrm{ATT}}$ as
$\sigma_V^2$ varies, while Figure~\ref{fig:numeric-local}(b) varies
$\sigma_V^2$ and $b^2$ jointly. In both sweeps, the empirical rates match the continuous-depth prediction and reproduce the
transition between expansion and contraction across
$\lambda_{\mathrm{MLP}}+\lambda_{\mathrm{ATT}}=0$.\\[2pt]
{\bf Global contraction.}
Next, we check the global contraction bound of Theorem~\ref{thm:global}
starting from $N=24$ tokens drawn independently and uniformly on $\Sph$.
We run $L=64$ layers with $d=128$, $m=512$, $T=8/d$, and
$\varphi=\mathrm{ReLU}$ at $\sigma_V=0.5$ and $\sigma_H=1$. Varying the
common bias scale $\sigma_b=\sigma_c\in\{0.6,0.7,\dots,1.2\}$ across
$256$ networks, Figure~\ref{fig:numeric-local}(c) shows that the
measured mean deficit $\Exp[1-\rho(X_{64})]$ remains strictly
below the theoretical upper bound $e^{-cT}\Exp[1-\rho(X_0)]$ from
Theorem~\ref{thm:global} and Remark~\ref{rem:gaussianH}.\\[2pt]
{\bf Jacobian.}
Starting from the synchronized state $X_0=(e_1,e_1,e_1,e_1)$ under the
same architecture as in the local separation experiments, we next
evaluate the discrete Jacobian $J_T$ at $X_0$ (the finite-depth
counterpart of $J_t$ in Section~\ref{sec:jacobian}). Applying the unit
transverse and longitudinal perturbations
\[
w_0^\perp=\tfrac{1}{\sqrt2}(e_2,-e_2,0,0),
\qquad
w_0^\parallel=\tfrac12(e_2,e_2,e_2,e_2),
\]
we estimate $T^{-1}\Exp[\log\|J_Tw_0\|]$ over $8192$
networks. As $\sigma_V^2$ increases, the measured rates track the
predicted quenched exponents $\lambda(J^\perp)$ and
$\lambda(J^\parallel)$ of Theorem~\ref{thm:jacobian}: the transverse
rate crosses zero into contraction while the longitudinal rate stays
positive (Figure~\ref{fig:numeric-jacobian}(a)).\\[2pt]
{\bf Backpropagation.}
With the same synchronized input and architecture as above, we evaluate the squared loss
$
\mathcal R(X)=\frac12\left\|(X^1-X^2)/\sqrt2-e_2\right\|^2.
$ We compute $\nabla_{X_0}\mathcal R(X_\ell)$ by
backpropagation across depths $\ell\in\{10,20,\dots,60,64\}$ over $4096$
networks and measure the logarithmic change in gradient norm,
\begin{equation}\label{eq:numeric-backprop}
\Exp\!\left[\log{\left(\|\nabla_{X_0}\mathcal R(X_\ell)\|/\|\nabla\mathcal R(X_\ell)\|\right)}\right].
\end{equation}
Because Theorem~\ref{thm:jacobian} yields the same exponents for
$J_t^\top$, \eqref{eq:numeric-backprop} is predicted to scale as
$\lambda(J^\perp)\ell\Delta t$. Figure~\ref{fig:numeric-jacobian}(b)
confirms this scaling on both sides of the threshold: backpropagated
gradients grow with depth at $\sigma_V^2=0$ ($\lambda(J^\perp)>0$) and
decay at $\sigma_V^2=0.8$ ($\lambda(J^\perp)<0$).\\[2pt]
{\bf Longitudinal quenched rate and trainability.}
Turning to optimization, we train $80$ initializations of a post-norm
transformer ($L=16$, $N=65$, $d=m=64$, $T=1$, $\varphi=\tanh$) on
CIFAR-10 for $20$ epochs (Appendix~\ref{app:tanh-sweep}) to examine how
the longitudinal quenched rate relates to trainability. At a
synchronized input $X_0\in\Diag$, we evaluate the quenched
longitudinal rate
$$
\hat{\lambda}_\parallel
:=L^{-1}\log\bigl(\|J_Tw_0^\parallel\|/\|w_0^\parallel\|\bigr),
$$
the finite-network analogue of $\Delta t\,\lambda(J^\parallel)$ in
Theorem~\ref{thm:jacobian}. The $80$ configurations span
${\hat\lambda}_\parallel \in[-1.52,0.51]$ while sharing the underlying initialization
draws and training data. When ${\hat\lambda}_\parallel$ is strongly negative,
early-layer gradients vanish as predicted by
Proposition~\ref{prop:training}, leaving the validation cross-entropy
at the uniform-prediction level $\log 10\approx 2.30$
(Figure~\ref{fig:numeric-jacobian}(c)). As ${\hat\lambda}_\parallel$ increases, the
validation loss drops sharply to a minimum near ${\hat\lambda}_\parallel=0$ before
rising again for larger positive rates.\\[2pt]
{\bf Quenched versus annealed rates.}
Finally, we compare three MLP initializations of a $64$-layer post-norm
transformer ($L=d=m=64$, $N=65$, $T=4$, $\varphi=\mathrm{GELU}$)
trained on CIFAR-10 for $20$ epochs (Appendix~\ref{app:cifar10}) to see
whether similar annealed rates can hide differences in trainability. At
a synchronized input $X_0\in\Diag$, we compute the quenched
rate ${\hat\lambda}_\parallel$ as above, alongside the annealed rate
\[
L^{-1}\log\Exp\!\left[
  \|J_Tw_0^\parallel\|^2/{\|w_0^\parallel\|^2}
\right],
\]
the finite-network counterparts of $\Delta t\,\lambda(J^\parallel)$ and
$\Delta t\,\bar\lambda(J^\parallel)$ in Theorem~\ref{thm:jacobian}.
Across the three configurations, the annealed rate remains close to
zero while ${\hat\lambda}_\parallel$ becomes increasingly negative
(Figure~\ref{fig:numeric-annealed-training}, left). Consequently, the
geometric-mean amplification $e^{64{\hat\lambda}_\parallel }$ drops from $0.998$ to $0.447$
and $0.108$ (middle), while the validation cross-entropy worsens from
$1.19$ to $1.40$ and $1.62$ (right).

\section{Conclusion}\label{sec:conclusion}

In this work we studied clustering and information propagation in deep
transformers at initialization. Our analysis establishes a sharp threshold
for local clustering with high probability, together with sufficient
conditions for global clustering. It also computes the typical and averaged
growth rates of two kinds of sensitivity: to transverse perturbations, which
separate tokens within a cluster, and to longitudinal perturbations, which
move them collectively.

These results refine earlier propagation diagnostics. They identify
hyperparameter regimes in which typical and averaged sensitivities behave in
qualitatively different ways, and likewise for transverse and longitudinal
perturbations. Through the chain rule, longitudinal contraction further
yields a vanishing-gradient criterion for the parameters of deep
architectures. Taken together, these distinctions can guide the choice of
initialization hyperparameters, since they separate three effects:
representation collapse, collective sensitivity, and the suppression of
parameter learning. 

\textbf{Limitations and future work.} Our analysis holds at initialization, relies on Gaussian
weight distributions and on a continuous-depth, infinite-width model. Adapting
quantitative convergence estimates offers a natural route toward
finite-depth guarantees. Furthermore, measuring the transverse and longitudinal growth rates at successive training checkpoints would show how long the initial propagation regime persists as the weights evolve and could inform a theory of signal propagation throughout training. Our results also point to several other exciting
directions: sharp criteria for global clustering, the evolution of the
exponents during training, the computation of Lyapunov exponents for
non-synchronized invariant measures, and identifying when the resulting
initialization guidance improves learning in practice. More generally, we
hope this work helps build a bridge between the theory of random dynamical
systems and the design of deep architectures.
\newpage
\subsection*{AI use statement}
Generative AI tools were used in this work to review mathematical proofs for potential errors or gaps, to assist with drafting and editing the manuscript, and to assist with writing code used in the numerical experiments. All AI-assisted outputs were reviewed by the authors before being incorporated into the work. The authors take full responsibility for the correctness of the mathematical arguments, code, experimental results, and final content of the paper.

\subsection*{Reproducibility statement}

The theoretical results are proved in the appendices.
Section~\ref{sec:setup} specifies the discrete updates and the limiting
stochastic model. The local conditions can be evaluated from the
coefficients in \eqref{eq:constants} and \eqref{eq:A}, while the global
condition uses the constant in \eqref{eq:cmlp}. The appendices provide
the overlap calculations, the estimates of their remainders, and the
complete stopping and linearization arguments used in the main results.
The assumptions under which these calculations apply are stated in
Section~\ref{sec:setup}, and the cases they leave open in
Section~\ref{sec:conclusion}. 

\subsection*{Acknowledgments}
AA and GB acknowledge partial support from the Swiss National Science Foundation (SNSF) under project grant No.~2000-1-243054. MS is supported by G-Research through the NextGen Scholarship. Calculations were performed on UBELIX (\url{https://www.id.unibe.ch/hpc}), the HPC cluster at the University of Bern.

\bibliography{iclr2027_conference}
\bibliographystyle{iclr2027_conference}

\appendix

\section{Definitions and estimates on covariance}\label{app:generator}

In this appendix we recall the generator and the
carr\'e du champ  and identify the MLP covariance of
Section~\ref{sec:setup}. We will also present the Karhunen-Loève expansion of the Gaussian field from \eqref{eq:hom}

\paragraph{Generator and carr\'e du champ.}
For a smooth $f:\Mman\to\Real$, the generator of \eqref{eq:hom} is
\[
\Lgen f(X):=\lim_{h\downarrow0}\frac1h\,
\Exp\bigl[f(X_h)-f(X)\mid X_0=X\bigr],
\]
so that $f(X_t)-\int_0^t\Lgen f(X_s)\,ds$ is a martingale and
$\Lgen f$ is the drift of $f(X_t)$. The carr\'e du champ
$\Gamma(f,g):=\Lgen(fg)-f\Lgen g-g\Lgen f$ measures the fluctuation
around that drift: the martingale part of $f(X_t)$ has quadratic
variation $\int_0^t\Gamma(f,f)(X_s)\,ds$. For a finite-dimensional
diffusion $dX=b\,dt+\sigma\,dW$ these are
$\Lgen f=\langle b,\nabla f\rangle+\tfrac12\tr(\sigma\sigma^\top\nabla^2f)$
and $\Gamma(f,f)=\|\sigma^\top\nabla f\|^2$. The attention noise in
\eqref{eq:hom} is indexed by $\theta$ rather than by finitely many
coordinates, but it enters $\Lgen$ and $\Gamma$ only through its
covariance, the sum over noise coordinates being replaced by an integral
against $\rho_*$. Lemma~\ref{lem:secondmoments} computes that
covariance. We write $\Lgen_{\mathrm{MLP}},\Gamma_{\mathrm{MLP}}$ and
$\Lgen_{\mathrm{hom}},\Gamma_{\mathrm{hom}}$ for the contributions of the
two noises.

\paragraph{Regularity of the flow.}

Let $h(x)$ be a Hilbert-space representation of the scalar covariance, so
that $\langle h(x),h(y)\rangle=\kappa(\langle x,y\rangle)$. For
$u\in T_x\Sph$ and $v\in T_y\Sph$, differentiating this identity gives
\[
\langle D_uh(x),D_vh(y)\rangle
=\kappa'(\langle x,y\rangle)\langle u,v\rangle
+\kappa''(\langle x,y\rangle)\langle u,y\rangle\langle x,v\rangle .
\]
In a smooth local tangent frame, the relation
$1-\langle x,y\rangle=O(\|x-y\|^2)$ and the boundedness of $\kappa''$
show that the squared Hilbert-norm increment of these derivatives is
$O(\|x-y\|^2)$. Thus the projected MLP coefficient has locally Lipschitz
first derivatives. For the attention coefficient, differentiating the
softmax weights gives the corresponding bounds in $L^2(\rho_*)$, since
the Gaussian parameter law has the required moments. The usual
differentiable-flow theorem for It\^o equations therefore gives a $C^1$
flow, which is defined for all times because the state space is compact.

\paragraph{The MLP covariance.}
The following lemma justifies the covariance formula of
Section~\ref{sec:setup} and records the structure of $\kappa$ used in
Lemma~\ref{prop:mlpdiss} and Lemma~\ref{rem:antipodal}.

\begin{lemma}\label{lem:mlpcov}
For the block \eqref{eq:finite_mlp},
$\Exp[G^m_\ell(x)G^m_\ell(y)^\top]=\kappa(\langle x,y\rangle)\Idm$ with
$\kappa$ as in Section~\ref{sec:setup}, independently of $m$. Moreover
$\kappa(r)=\sum_{n\ge0}k_nr^n$ with $k_n\ge0$ and
$\sum_nk_n<\infty$. If $\varphi$ is odd and $\sigma_b=\sigma_c=0$, then
$\kappa$ is odd. If $\sigma_b>0$ or $\sigma_c>0$, and $\varphi$ is not
almost everywhere zero, then $\kappa(1)+\kappa(-1)>0$. Moreover $\sum_n nk_n=d^{-1}\Exp[\varphi'(\sqrt v\,Z)^2]\le\mathrm{Lip}(\varphi)^2/d<\infty$,
where $Z\sim\mathcal N(0,1)$ and $v=1/d+\sigma_b^2$. In particular $\kappa\in C^1([-1,1])$,
its derivative is given by the termwise differentiated series, and
$\kappa'(1)=d^{-1}\Exp[\varphi'(\sqrt v\,Z)^2]$.
\end{lemma}

\begin{proof}
Write $G^m_\ell(x)=m^{-1/2}A\,\varphi(g(x))+c$ with
$g(x):=U x/\sqrt d+b$. The entries of $A$ are independent standard
Gaussians, independent of $g$, so
$\Exp[(Aa)(Aa')^\top\mid g]=\langle a,a'\rangle\Idm$, while the cross
terms with $c$ vanish. Hence
$\Exp[G^m_\ell(x)G^m_\ell(y)^\top]
=m^{-1}\sum_{k=1}^m\Exp[\varphi(g_k(x))\varphi(g_k(y))]\Idm+\sigma_c^2\Idm$,
and the $m$ summands are equal, which gives the stated formula. Each
$(g_k(x),g_k(y))$ is a centered Gaussian pair with variances
$v:=1/d+\sigma_b^2$ and covariance $r/d+\sigma_b^2$, $r=\langle
x,y\rangle$. Expanding $z\mapsto\varphi(\sqrt vz)$ in normalized Hermite
polynomials with coefficients $a_n$, which is possible because a
Lipschitz $\varphi$ is square integrable under the Gaussian, Mehler's
formula gives
\[
\kappa(r)=\sigma_c^2+\sum_{n\ge0}a_n^2\Bigl(\frac{r/d+\sigma_b^2}{v}\Bigr)^n .
\]
Expanding each power binomially produces only nonnegative coefficients
in $r$, and the series converges at $r=1$, where it equals
$\sigma_c^2+\sum_na_n^2<\infty$. This proves the expansion. If $\varphi$
is odd, $a_n=0$ for even $n$, and with $\sigma_b=\sigma_c=0$ every term
is an odd power of $r$. Finally
$\kappa(1)+\kappa(-1)=2\sigma_c^2+\sum_na_n^2(1+\varrho^n)$ with
$\varrho:=(\sigma_b^2-1/d)/v\in(-1,1]$. Every term is nonnegative, the
first is positive if $\sigma_c>0$, and if $\sigma_b>0$ then
$|\varrho|<1$, so every $n$ with $a_n\ne0$ contributes positively.

For the derivative, let $f(z):=\varphi(\sqrt v\,z)$ and let $h_n$ be the normalized
Hermite polynomials, so that $a_n=\Exp[f(Z)h_n(Z)]$. Since $\varphi$ is Lipschitz, $f$ is
absolutely continuous, with $|f'|\le\sqrt v\,\mathrm{Lip}(\varphi)$ almost everywhere and
at most linear growth. The polynomials satisfy $h_n'=\sqrt n\,h_{n-1}$ and
$zh_{n-1}(z)-h_{n-1}'(z)=\sqrt n\,h_n(z)$. Gaussian integration by parts,
$\Exp[g'(Z)]=\Exp[Zg(Z)]$ for absolutely continuous $g$ with $\Exp|g'(Z)|<\infty$,
applied to $g=fh_{n-1}$, gives
\[
\Exp[f'(Z)h_{n-1}(Z)]=\Exp\bigl[f(Z)\bigl(Zh_{n-1}(Z)-h_{n-1}'(Z)\bigr)\bigr]=\sqrt n\,a_n ,
\qquad n\ge1 .
\]
Since $f'\in L^2(\gamma)$ and $(h_n)$ is an orthonormal basis of $L^2(\gamma)$, Parseval's
identity yields
\[
\sum_{n\ge1}n a_n^2=\Exp[f'(Z)^2]=v\,\Exp[\varphi'(\sqrt v\,Z)^2]\le v\,\mathrm{Lip}(\varphi)^2 .
\]
Now write $(r/d+\sigma_b^2)/v=\alpha r+\beta$ with $\alpha:=1/(dv)$ and
$\beta:=\sigma_b^2/v$, so that $\alpha,\beta\ge0$ and $\alpha+\beta=1$. The binomial
expansion gives $k_m=\sum_{n\ge m}a_n^2\binom nm\alpha^m\beta^{n-m}$ for $m\ge1$, and,
all terms being nonnegative, Tonelli's theorem yields
\[
\sum_{m\ge1}m k_m=\sum_{n\ge1}a_n^2\sum_{m=1}^n m\binom nm\alpha^m\beta^{n-m}
=\sum_{n\ge1}a_n^2\,n\alpha(\alpha+\beta)^{n-1}
=\alpha\sum_{n\ge1}na_n^2=\frac1d\,\Exp[\varphi'(\sqrt v\,Z)^2].
\]
Finally, $|nk_nr^{n-1}|\le nk_n$ on $[-1,1]$, so the differentiated series converges
uniformly there by the Weierstrass test, which gives $\kappa\in C^1([-1,1])$ with
$\kappa'(r)=\sum_n nk_nr^{n-1}$.
\end{proof}
\paragraph{Karhunen-Loève expansion of the random Gaussian field.}
As detailed for example in \citet{rasmussen2006gaussian}, Gaussian random fields defined on a compact set with a sufficiently regular covariance kernel admit a Karhunen-Loève expansion. In the case studied, the expansion of the Gaussian field \(B_t(x)\) may be represented as
\[B_t(x)=\underset{k=0}{\overset{\infty}{\sum}}\sigma_k(x)B_t^k,\]
where \(\{B_t^k\}_{k\in \mathbb{N}}\) is a collection of independent standard Brownian motions and
\[
\sigma_k(x)=\sqrt{\lambda_k}\varphi_k(x).
\]
Here, \((\varphi_k)_{k\in\mathbb{N}}\) is an orthonormal basis of eigenfunctions with eigenvalues \((\lambda_k)_{k\in\mathbb{N}}\) of the compact operator
\[
T_\kappa:L^2(\mathbb{S}^{d-1},\R^d)\rightarrow L^2(\mathbb{S}^{d-1},\R^d),
\]
defined by integration with respect to the uniform measure on \(\mathbb{S}^{d-1}\), denoted by \(\sigma_{d-1}\), as
\[
T_\kappa\varphi(x):=\int_{\mathbb{S}^{d-1}}\kappa(x,y)\varphi(y)d\sigma_{d-1}(y).
\]
Since the covariance matrix is determined by \(\kappa\mathbbm{1}_d\), the operator \(T_\kappa\) acts independently on each component. Therefore, each scalar eigenfunction \(\tilde{\varphi}(x)\) of the operator
\[\tilde{T}_\kappa: L^2(\mathbb{S}^{d-1},\R)\rightarrow L^2(\mathbb{S}^{d-1}, \R)\]
\[\tilde{T}_\kappa\tilde{\varphi}:=\int _{\mathbb{S}^{d-1}}K(x,y)\tilde{\varphi}(y)d\sigma_{d-1}(y)\] gives rise to the \(d\) vector-valued eigenfunctions
\[
\tilde{\varphi}(x)e_1,\ldots,\tilde{\varphi}(x)e_d,
\]
with the same eigenvalue, where \((e_j)_{j=1}^d\) is the canonical basis of \(\R^d\). Accordingly, the functions \(\sigma_k\) are ordered in blocks of \(d\) vectors, each having only one non-zero component.

\section{Proof of the pairwise boundary expansion}\label{app:pairwise}

In this Appendix, we will prove Lemma~\ref{lem:pairwise}, which gives an expansion near synchronization of the action of both the generator \(\Lgen\) and the carré-du-champ \(\Gamma\) on the distance between tokens. This will be crucial in the proof of Theorem~\ref{thm:main}

In Lemma~\ref{lem:secondmoments} and Lemma~\ref{lem:genoverlap} we will compute the action of the generator on the overlaps, while in Lemma~\ref{lem:decoupling} and Lemma~\ref{lem:lip} we will show useful estimates for the proof of Theorem~\ref{thm:main}. We begin with writing the attention field as the value
matrix applied to a weighted average of the tokens. For $\theta=(V,H)$ and
a configuration $X$, set
\begin{equation}\label{eq:mavr}
m_i(\theta,X):=\Attn_\theta[X](X^i)=V\tilde m_i,
\qquad
\tilde m_i:=\sum_k w^i_kX^k,
\qquad
w^i_k\propto e^{\langle HX^i,X^k\rangle},
\end{equation}
where $\sum_kw^i_k=1$.
We introduce the following quantities
\begin{equation}\label{eq:scov}
    s_{ij}=\sigma_V^2\,\Exp_H\bigl[\langle\tilde m_i,\tilde m_j\rangle\bigr],
\qquad
s_i:=s_{ii},
\end{equation}
\begin{equation}\label{eq:deltacov}
    \delta_{ij}:=s_i+s_j-2s_{ij}=\sigma_V^2\Exp_H\|\tilde m_i-\tilde m_j\|^2.
\end{equation}
The following identities express the second moments in terms of these
weights and the pairwise deficits.

\begin{lemma}\label{lem:secondmoments}
The following identities hold:
$$\Exp_\theta[m_im_j^\top]=\frac{s_{ij}}{d}\Idm,$$
\begin{equation}\label{eq:exactmoments}
\|\tilde m_i\|^2=1-\sum_{k,l}w^i_kw^i_l\,u_{kl},
\qquad
\langle\tilde m_i,\tilde m_j\rangle=1-\sum_{k,l}w^i_kw^j_l\,u_{kl}.
\end{equation}
\end{lemma}

\begin{proof}
We first condition on $H$, so that the weighted averages are fixed when
taking the expectation over $V$. Since $V$ has i.i.d.\
$\mathcal{N}(0,\sigma_V^2/d)$ entries and is independent of $H$, for fixed
$p,q$ we have
$\Exp_V[Vpq^\top V^\top]=\frac{\sigma_V^2}{d}\langle p,q\rangle\Idm$.
Applying this identity to the two weighted averages and then taking the
expectation over $H$ gives the stated covariance. To obtain
\eqref{eq:exactmoments}, we expand
$\langle\tilde m_i,\tilde m_j\rangle=\sum_{k,l}w^i_kw^j_l\rho_{kl}
=\sum_{k,l}w^i_kw^j_l(1-u_{kl})$ and use
$\sum_kw^i_k=\sum_lw^j_l=1$. The identity for the squared norm is the
case in which the two weighted averages coincide.
\end{proof}
We define the following coefficients
\begin{equation}\label{eq:bq}
b_\kappa(r)=-\kappa(d-1)r+\kappa(r)(d-2+r^2),
\qquad
q_\kappa(r)=2(1-r^2)\bigl(\kappa(1)-r\kappa(r)\bigr).
\end{equation}
\begin{lemma}\label{lem:genoverlap}
For $i\ne j$, the MLP contribution satisfies
\[
\Lgen_{\mathrm{MLP}}\rho_{ij}=b_\kappa(\rho_{ij}),
\qquad
\Gamma_{\mathrm{MLP}}(\rho_{ij},\rho_{ij})=q_\kappa(\rho_{ij}),
\]
where $b_\kappa,q_\kappa$ are defined in \eqref{eq:bq}. The attention
contribution is
\begin{align}
\Lgen_{\mathrm{hom}}\rho_{ij}
&=\frac{1}{2d}\Bigl[(1-\rho_{ij})(d-2-\rho_{ij})(s_i+s_j)-(d-2+\rho_{ij}^2)\,\delta_{ij}\Bigr],\label{eq:Lhom}\\
\Gamma_{\mathrm{hom}}(\rho_{ij},\rho_{ij})
&=\frac{1-\rho_{ij}^2}{d}\bigl(\delta_{ij}+2(1-\rho_{ij})s_{ij}\bigr).\label{eq:Ghom}
\end{align}
Since the MLP and attention noises have no cross-variation, their
contributions add to give $\Lgen$ and $\Gamma$.
\end{lemma}

\begin{proof}
For the MLP contribution, we apply It\^o's formula to
$\langle X^i,X^j\rangle$, using the covariance
$\kappa(\rho_{ij})\Idm$ between the two Gaussian increments and
$\kappa(1)\Idm$ for each individual increment. The projection identities
$\tr(P_{X^i}P_{X^j})=d-2+\rho_{ij}^2$ and $\tr(P_{X^i})=d-1$
then give $b_\kappa$ and $q_\kappa$ in \eqref{eq:bq}.
For attention, the same calculation uses
the second moments from Lemma~\ref{lem:secondmoments} and gives
\[
\Lgen_{\mathrm{hom}}\rho_{ij}=\frac{1}{d}(d-2+\rho_{ij}^2)s_{ij}-\frac{d-1}{2d}\rho_{ij}(s_i+s_j),
\]
where the two coefficients follow from the same projection identities.
Substituting $s_{ij}=\tfrac12(s_i+s_j-\delta_{ij})$ and factoring
$d-2+r^2-(d-1)r=(1-r)(d-2-r)$ then yields \eqref{eq:Lhom}.

To compute the quadratic variation, we write the martingale coefficient of
the overlap as
$\Psi_{ij}=\langle P_{X^i}X^j,m_i\rangle+\langle P_{X^j}X^i,m_j\rangle$,
whose squared expectation contributes $\Exp_\theta[\Psi_{ij}^2]$.
The Gaussian identity
$\Exp_V[\langle p,Vq\rangle\langle p',Vq'\rangle]=\frac{\sigma_V^2}{d}\langle p,p'\rangle\langle q,q'\rangle$
reduces this expectation to inner products of the projected tokens. Using
$\|P_{X^i}X^j\|^2=\|P_{X^j}X^i\|^2=1-\rho_{ij}^2$ and
$\langle P_{X^i}X^j,P_{X^j}X^i\rangle=-\rho_{ij}(1-\rho_{ij}^2)$, we obtain
\[
\Gamma_{\mathrm{hom}}(\rho_{ij},\rho_{ij})=\frac{1-\rho_{ij}^2}{d}\bigl(s_i+s_j-2\rho_{ij}s_{ij}\bigr).
\]
The identity
$s_i+s_j-2\rho_{ij}s_{ij}=\delta_{ij}+2(1-\rho_{ij})s_{ij}$ now gives
\eqref{eq:Ghom}.
\end{proof}
The following lemma will be vital in the proof of Lemma~\ref{lem:pairwise}.
\begin{lemma}\label{lem:decoupling} Recall \eqref{eq:scov} and \eqref{eq:deltacov}.
For every $X\in\Mman$ and every $i\ne j$,
\[
\bigl|s_i-\sigma_V^2\bigr|\le\sigma_V^2M(X),
\qquad
\bigl|s_{ij}-\sigma_V^2\bigr|\le\sigma_V^2M(X),
\qquad
\delta_{ij}\le 16\,L_{\mathrm{att}}^2\thickspace u_{ij}(X)\,M(X),
\]
with \begin{equation}\label{eq:latt}L_{\mathrm{att}}^2:=\sigma_V^2\Exp_H\|H\|_{\mathrm{op}}^2.\end{equation}
\end{lemma}

\begin{proof}
The first two estimates follow by averaging \eqref{eq:exactmoments}:
the weights are nonnegative and sum to one, while every deficit satisfies
$u_{kl}\le M$. For the third estimate, we use the cancellation
$\sum_k(w^i_k-w^j_k)=0$ to write
$\tilde m_i-\tilde m_j=\sum_k(w^i_k-w^j_k)(X^k-X^i)$. This centers
the token positions at $X^i$ and gives
\[
\|\tilde m_i-\tilde m_j\|\le\Bigl(\max_k\|X^k-X^i\|\Bigr)\sum_k\bigl|w^i_k-w^j_k\bigr|
\le\sqrt{2M}\thickspace\sum_k\bigl|w^i_k-w^j_k\bigr| .
\]
It remains to bound the change in the weights by the distance between the
two queries. The weights are softmaxes of
the logit vectors $a_k=\langle HX^i,X^k\rangle$ and
$b_k=\langle HX^j,X^k\rangle$. Along the interpolation
$w(\theta):=\mathrm{softmax}(a+\theta(b-a))$, set $c:=b-a$.
Differentiating yields
$\frac{d}{d\theta}w_k=w_k(c_k-\sum_lw_lc_l)$, from which
$\sum_k|\frac{d}{d\theta}w_k|\le2\|c\|_\infty$ and hence
$\sum_k|w^i_k-w^j_k|\le2\|c\|_\infty$. Since
$c_k=\langle H(X^j-X^i),X^k\rangle$ and $\|X^k\|=1$, we have
\[
\|c\|_\infty\le\|H\|_{\mathrm{op}}\|X^i-X^j\|=\|H\|_{\mathrm{op}}\sqrt{2u_{ij}} .
\]
Combining the weight estimate with the centered representation gives
$\|\tilde m_i-\tilde m_j\|\le4\|H\|_{\mathrm{op}}\sqrt{M u_{ij}}$.
Squaring and taking $\sigma_V^2\Exp_H$ proves the remaining bound.
\end{proof}

\begin{lemma}\label{lem:lip}
For every $X\in\Mman$ and every $i\ne j$,
\[
\delta_{ij}\le L^2_{\mathrm{att}}\|X^i-X^j\|^2,
\]
with \(L_{\text{att}}\) defined as in \eqref{eq:latt}. 
If $H_{ab}\sim\mathcal{N}(0,\sigma_H^2/d)$, then
$L^2_{\mathrm{att}}\le\sigma_V^2d\sigma_H^2$.
\end{lemma}

\begin{proof}
Fix the token configuration and regard the weighted average $\tilde m$
in \eqref{eq:mavr} as a function of the query $x$.
Differentiating its softmax weights shows that $D_h\tilde m(x)$ is
the covariance, under $w(x)$, between $X^k$ and
$\langle Hh,X^k\rangle$. The Cauchy--Schwarz inequality and
$\|X^k\|=1$ consequently give
$\mathrm{Lip}(\tilde m)\le\|H\|_{\mathrm{op}}$.
Since 
$\delta_{ij}=\sigma_V^2\Exp_H\|\tilde m_i-\tilde m_j\|^2$, taking the
squared Lipschitz bound and averaging over $H$ proves the first assertion.
For the stated Gaussian law, the further estimate follows from
$\Exp_H\|H\|^2_{\mathrm{op}}\le\Exp_H\|H\|_F^2=d\sigma_H^2$.
\end{proof}
\begin{lemma}\label{lem:pairwise}
Let $d\ge3$. There exist $M_*\in(0,1)$ and $C\ge1$, depending only on
$d,\sigma_V,\sigma_H$ and the kernel $\kappa$, such that for every $X\in\Mman$ with
$M(X)\le M_*$ and every $i\ne j$,
\begin{equation}\label{eq:pairexp}
\begin{aligned}
\bigl|\Lgen u_{ij}(X)+\Lstar\,u_{ij}(X)\bigr|
&\le C\,u_{ij}(X)\,M(X),\\
\bigl|\Gamma(u_{ij},u_{ij})(X)-\Sigma\,u_{ij}(X)^2\bigr|
&\le C\,u_{ij}(X)^2\,M(X),
\end{aligned}
\end{equation}
where
\begin{equation}\label{eq:constants}
\Lstar:=\kappa(1)(d-3)-\kappa'(1)(d-1)+\frac{\sigma_V^2}{d}(d-3),
\qquad
\Sigma:=4\bigl(\kappa(1)+\kappa'(1)\bigr)+\frac{4\sigma_V^2}{d} .
\end{equation}
In particular $\Sigma\ge4\kappa(1)>0$.
\end{lemma}
\begin{proof}
Fix a pair $i\ne j$ and write $u:=u_{ij}$ and $M:=M(X)$, so that
$u\le M$. Throughout the proof, $C$ denotes a constant depending only on
$d,\sigma_V,\sigma_H$ and the kernel $\kappa$, and its
value may change from line to line. We first expand the overlap drift,
using the preceding lemma to replace the attention moments by their values
at synchronization.

For the MLP part, $b_\kappa(1)=0$ and $b_\kappa'(1)=\lb$ give
$b_\kappa(1-u)=-\lb u+O(u^2)=a_\kappa u+O(u^2)$, where
$a_\kappa:=\kappa(1)(d-3)-\kappa'(1)(d-1)$. The remainder has the required
form because $u^2\le uM$. For attention, substituting
$1-\rho_{ij}=u$ and $d-2-\rho_{ij}=d-3+u$ into \eqref{eq:Lhom} gives
\[
\Lgen_{\mathrm{hom}}\rho_{ij}=\frac{1}{2d}\bigl[u(d-3+u)(s_i+s_j)-(d-2+\rho_{ij}^2)\delta_{ij}\bigr].
\]
Lemma~\ref{lem:decoupling} bounds the error in replacing
$s_i+s_j$ by its synchronized value through
$|s_i+s_j-2\sigma_V^2|\le2\sigma_V^2M$. Using this estimate together
with the bound on $\delta_{ij}$ and $d-2+\rho_{ij}^2\le d-1$, we obtain
\[
\Bigl|\Lgen_{\mathrm{hom}}\rho_{ij}-\frac{\sigma_V^2(d-3)}{d}u\Bigr|
\le\frac{1}{2d}\Bigl[u(d-3)\,2\sigma_V^2M+u^2(s_i+s_j)+(d-1)\,16L^2_{\mathrm{att}}uM\Bigr]
\le C\,uM .
\]
Adding the MLP contribution and using
$\Lgen u_{ij}=-\Lgen\rho_{ij}$ gives the first bound in
\eqref{eq:pairexp}, since
$\Lstar=a_\kappa+\sigma_V^2(d-3)/d$.

We next turn to the quadratic variation, where the leading term is
quadratic in the deficit. Expanding
$\kappa(1-u)=\kappa(1)-\kappa'(1)u+O(u^2)$ in \eqref{eq:bq} gives
$q_\kappa(1-u)=4(\kappa(1)+\kappa'(1))u^2+O(u^3)$ for the MLP part,
with $u^3\le u^2M$. For attention, the identity
$1-\rho_{ij}^2=u(2-u)$ rewrites \eqref{eq:Ghom} as
\[
\Gamma_{\mathrm{hom}}(\rho_{ij},\rho_{ij})=\frac{1}{d}u(2-u)\bigl(\delta_{ij}+2u\,s_{ij}\bigr).
\]
Replacing $s_{ij}$ by its synchronized value and estimating
$\delta_{ij}$ by Lemma~\ref{lem:decoupling}, we find
\[
\Bigl|\Gamma_{\mathrm{hom}}(\rho_{ij},\rho_{ij})-\frac{4\sigma_V^2}{d}u^2\Bigr|
\le\frac{1}{d}\Bigl[2u\,16L^2_{\mathrm{att}}uM+4u^2\sigma_V^2M+2u^3(\sigma_V^2+\sigma_V^2M)\Bigr]
\le C\,u^2M .
\]
The two noises have no cross-variation, and
$\Gamma(u_{ij},u_{ij})=\Gamma(\rho_{ij},\rho_{ij})$, so summing the
two expansions gives the second bound in \eqref{eq:pairexp} with
$\Sigma=4(\kappa(1)+\kappa'(1))+4\sigma_V^2/d$. The assumptions
$\kappa'(1)\ge0$ and $\kappa(1)>0$ also give
$\Sigma\ge4\kappa(1)>0$.

The constants are independent of $N$, since the bounds on the softmax
weights use only their nonnegativity and unit sum.
\end{proof}

\section{Proof of Theorem~\ref{thm:main}}\label{app:local}

The proof of Theorem~\ref{thm:main}(ii) uses the pairwise expansion near
$\Diag$ of Lemma~\ref{lem:pairwise}, while part (i) uses the exact overlap formulas for a selected
pair from Lemma~\ref{lem:genoverlap}. We use positive powers
to obtain decay near synchronization and negative powers to prevent a
positive deficit from tending to zero. To keep the sign determining
this choice explicit, set
\[
h_0:=\Lstar+\tfrac12\Sigma=-2(\lambda_{\mathrm{MLP}}+\lambda_{\mathrm{ATT}}),
\]
where the identities follow from Proposition~\ref{prop:closed}. Let
$C,M_*$ be the constants in Lemma~\ref{lem:pairwise}, and for
$\delta\in(0,M_*]$ write
$\mathcal{U}_\delta:=\{X\in\Mman:M(X)<\delta\}$.

For $p\in\Real\setminus\{0\}$ and $u_{ij}>0$, It\^o's formula gives
the identity used in both arguments:
\begin{equation}\label{eq:itopower}
\Lgen\bigl(u_{ij}^p\bigr)=p\,u_{ij}^p\Bigl(\frac{\Lgen u_{ij}}{u_{ij}}-\frac{1-p}{2}\,\frac{\Gamma(u_{ij},u_{ij})}{u_{ij}^2}\Bigr).
\end{equation}
For $p>0$, initially coincident pairs contribute zero, since pathwise
uniqueness and the common noises keep these pairs coincident. We will prove (
Lemma~\ref{lem:noncollision}) that every other deficit stays
positive at finite times. We may therefore apply the generator
identities after localization away from zero deficits and then remove the
localization. At configurations with coincident tokens, the inequalities
are understood on the corresponding invariant collision stratum.
Before the proof of Theorem\ref{thm:main}, we will present few technical Lemmas 
\begin{proposition}\label{prop:closed}
With $\lambda_{\mathrm{MLP}}$ and $\lambda_{\mathrm{ATT}}$ as in
\eqref{eq:lam1} and \eqref{eq:A},
\begin{equation}\label{eq:closedform}
-\tfrac12\Bigl(\Lstar+\tfrac12\Sigma\Bigr)
=\lambda_{\mathrm{MLP}}+\lambda_{\mathrm{ATT}} .
\end{equation}
\end{proposition}

\begin{proof}
Substituting the coefficients from \eqref{eq:constants}, we obtain
\[
2\Lstar+\Sigma
=2(d-1)\kappa(1)-2(d-3)\kappa'(1)
+\frac{2\sigma_V^2(d-1)}{d}
=-4(\lambda_{\mathrm{MLP}}+\lambda_{\mathrm{ATT}}).
\]
Dividing by $-4$ gives \eqref{eq:closedform}.
\end{proof}

\begin{lemma}\label{lem:noncollision}
If $X_0^i\ne X_0^j$, then almost surely $X_t^i\ne X_t^j$ for every finite
$t\ge0$.
\end{lemma}

\begin{proof}
We show that the logarithm of a positive deficit cannot diverge to minus
infinity in finite time. The exact overlap formulas and
Lemma~\ref{lem:lip} give a constant $C$ such that, on $\Mman$,
\[
|\Lgen u_{ij}|\le C u_{ij},\qquad
\Gamma(u_{ij},u_{ij})\le C u_{ij}^2 .
\]
For the MLP contribution, these bounds follow from $b_\kappa(1)=0$
and $\kappa(1)-r\kappa(r)=O(1-r)$. For attention, we substitute
$\delta_{ij}\le2L_{\mathrm{att}}^2u_{ij}$ and
$|s_i|,|s_{ij}|\le\sigma_V^2$ into
\eqref{eq:Lhom}--\eqref{eq:Ghom}. It\^o's formula, applied before the
deficit reaches zero, therefore writes $\log u_{ij}(X_t)$ as its initial
value plus a drift with bounded rate and a continuous local martingale with
bounded quadratic-variation rate. After localization, both terms have finite
limits at any finite stopping time, which excludes the divergence of
$\log u_{ij}$ at a finite collision time.
\end{proof}
\subsection{Clustering}\label{app:local-clustering}

When $h_0>0$, taking $p$ small in \eqref{eq:itopower} leaves a strictly
negative leading coefficient. We first show that this coefficient dominates
the remainders throughout a sufficiently small neighbourhood, with a choice
of $p$ that is the same for all pairs.

\begin{lemma}\label{lem:localdiss}
Suppose $h_0>0$. Then there exist $p\in(0,1)$, $\delta\in(0,M_*]$ and $c_0>0$
such that
\[
\Lgen V_p(X)\le-c_0\,V_p(X)\qquad\text{for every }X\in\mathcal{U}_\delta .
\]
\end{lemma}

\begin{proof}
Fix $X\in\mathcal{U}_\delta$ and a pair $i\ne j$ with $u_{ij}>0$.
Since the quadratic-variation term in \eqref{eq:itopower} has a negative
coefficient for $p\in(0,1)$, we use the upper drift bound and the lower
quadratic-variation bound from Lemma~\ref{lem:pairwise}:
\[
\frac{\Lgen u_{ij}}{u_{ij}}\le-\Lstar+CM,
\qquad
\frac{\Gamma(u_{ij},u_{ij})}{u_{ij}^2}\ge\Sigma-CM .
\]
Substituting these bounds into the power identity, and using $1-p>0$, gives
\[
\Lgen\bigl(u_{ij}^p\bigr)
\le p\,u_{ij}^p\Bigl(-\Lstar-\tfrac12\Sigma+\tfrac{p}{2}\Sigma+CM\bigl(1+\tfrac{1-p}{2}\bigr)\Bigr)
\le p\,u_{ij}^p\Bigl(-h_0+\tfrac{p}{2}\Sigma+2CM\Bigr).
\]
We first choose $p\in(0,1)$ so that
$\tfrac{p}{2}\Sigma\le\tfrac{h_0}{4}$, and then
$\delta\in(0,M_*]$ so that $2C\delta\le\tfrac{h_0}{4}$.
The bracket is consequently at most $-\tfrac{h_0}{2}$ on
$\mathcal{U}_\delta$, which gives
$\Lgen(u_{ij}^p)\le-\tfrac{ph_0}{2}u_{ij}^p$. Pairs with
$u_{ij}=0$ remain coalesced and contribute nothing, so summing over all
pairs proves the lemma with $c_0:=ph_0/2$.
\end{proof}

As $p\downarrow0$, the condition used in this proof approaches
$\Lstar+\Sigma/2>0$, retaining the quadratic-variation contribution.
For comparison, setting $p=1$ removes this contribution from
\eqref{eq:itopower}, and the same calculation then requires
$\Lstar>0$.

\begin{proof}[Proof of Theorem~\ref{thm:main}(ii)]
By Proposition~\ref{prop:closed}, the assumption
$\lambda_{\mathrm{MLP}}+\lambda_{\mathrm{ATT}}<0$ is equivalent to
$h_0>0$. Let $p,\delta,c_0$ be given by
Lemma~\ref{lem:localdiss}, and set $\eta_0:=\delta^p$. For
$0<\eta\le\eta_0$ and $X_0$ satisfying $V_p(X_0)<\eta$, define
$\tau:=\inf\{t\ge0:V_p(X_t)\ge\eta\}$.
Since $M(X)^p\le V_p(X)$, the inequality
$V_p(X)<\eta\le\delta^p$ implies $M(X)<\delta$.
Thus $\{V_p<\eta\}\subseteq\mathcal U_\delta$, and the drift bound of
Lemma~\ref{lem:localdiss} applies throughout $[0,\tau)$.

We apply It\^o's formula up to $\tau$, with an additional localization
that keeps every initially positive deficit away from zero.
Initially coincident pairs remain coincident and contribute zero.
By Lemma~\ref{lem:noncollision}, the additional stopping times tend to
infinity, leaving $V_p(X_{t\wedge\tau})$ as a nonnegative local
supermartingale and hence a supermartingale.
Doob's maximal inequality gives
\[
\Prob_{X_0}\Bigl(
\sup_{t\ge0}V_p(X_{t\wedge\tau})\ge\eta
\Bigr)
\le\frac{V_p(X_0)}{\eta}.
\]
By continuity, $V_p(X_\tau)=\eta$ on $\{\tau<\infty\}$, so
\[
\Prob_{X_0}(\tau=\infty)
\ge1-\frac{V_p(X_0)}{\eta}.
\]

To prove convergence on the non-exit event, we retain the strictly
negative drift in the same localized calculation. Fatou's lemma gives
\[
\Exp_{X_0}\left[\int_0^\tau V_p(X_s)\,ds\right]
\le c_0^{-1}V_p(X_0)<\infty,
\]
and therefore $\int_0^\tau V_p(X_s)\,ds<\infty$ almost surely.
The stopped supermartingale also converges almost surely to a finite
limit. On $\{\tau=\infty\}$, this limit must be zero, since a positive
limit would contradict the finiteness of the time integral.
Since $u_{ij}(X_t)^p\le V_p(X_t)$ for every pair, all deficits tend to
zero on the same event.

Given $\varepsilon\in(0,1)$, fix $\eta=\eta_0$ and define
\[
\delta_\varepsilon
:=\left(\frac{\varepsilon\eta_0}{\binom N2}\right)^{1/p}.
\]
If $u_{ij}(X_0)<\delta_\varepsilon$ for every $i\ne j$, then
\[
V_p(X_0)=\sum_{i<j}u_{ij}(X_0)^p
<\binom N2\delta_\varepsilon^p
=\varepsilon\eta_0<\eta_0.
\]
The preceding stopping argument therefore applies and yields
\[
\Prob_{X_0}\bigl(
\lim_{t\to\infty}u_{ij}(X_t)=0\ \text{for all }i\ne j
\bigr)
\ge\Prob_{X_0}(\tau=\infty)
\ge1-\frac{V_p(X_0)}{\eta_0}
\ge1-\varepsilon.
\]
This proves part (ii), with $\delta_\varepsilon$ as the radius in its
statement.
\end{proof}

\subsection{Repulsion}\label{app:local_rep}

\begin{proof}[Proof of Theorem~\ref{thm:main}(i)]
Fix a pair $i\ne j$ with $u_{ij}(X_0)>0$, write $u:=u_{ij}$, and set
$h:=2(\lambda_{\mathrm{MLP}}+\lambda_{\mathrm{ATT}})>0$.
We first establish a negative-power estimate when this pair is close,
without restricting the other tokens.

Using $\delta_{ij}=s_i+s_j-2s_{ij}$ in
\eqref{eq:Lhom}, \eqref{eq:Ghom} gives
\[
\Lgen_{\mathrm{hom}}\log u
=-\frac{d-1}{2d}(s_i+s_j)
+\frac{d-3+u}{2du}\delta_{ij}
\ge-\frac{\sigma_V^2(d-1)}{d}
=2\lambda_{\mathrm{ATT}},
\]
since $d\ge3$, $\delta_{ij}\ge0$ and $s_i,s_j\le\sigma_V^2$.
For the MLP contribution, Taylor expansion in \eqref{eq:bq} gives
\[
\Lgen_{\mathrm{MLP}}\log u
=-\frac{b_\kappa(1-u)}{u}
-\frac{q_\kappa(1-u)}{2u^2}
=2\lambda_{\mathrm{MLP}}+O(u).
\]
Consequently, for sufficiently small $u>0$,
$\Lgen\log u\ge h-Cu$, uniformly in the other token positions.
Moreover, Lemmas~\ref{lem:genoverlap} and~\ref{lem:lip} give a
constant $K<\infty$ such that
$\Gamma(u,u)/u^2\le K$ whenever $u>0$.
Choose $q>0$ and $\delta>0$ sufficiently small that
$C\delta+qK/2\le h/2$. Then
\[
\Lgen(u^{-q})
=q\,u^{-q}\left(
-\Lgen\log u+\frac q2\frac{\Gamma(u,u)}{u^2}
\right)
\le-\frac{qh}{2}u^{-q}
\qquad\text{on }\{0<u<\delta\}.
\]

Suppose first that $0<u(X_0)<\delta$. For
$0<\varepsilon<u(X_0)$, define
\[
\tau_\varepsilon:=\inf\{t\ge0:u(X_t)\le\varepsilon\},
\qquad
\tau_\delta:=\inf\{t\ge0:u(X_t)\ge\delta\}.
\]
The preceding generator inequality makes
$u(X_{t\wedge\tau_\varepsilon\wedge\tau_\delta})^{-q}$
a nonnegative supermartingale. By continuity and optional stopping,
\[
\Prob_{X_0}(\tau_\varepsilon<\tau_\delta)
\le\varepsilon^q u(X_0)^{-q}.
\]
Letting $\varepsilon\downarrow0$ therefore gives
\begin{equation}\label{eq:nocollapseintube}
\Prob_{X_0}\bigl(
u(X_t)\to0\ \text{and}\ \tau_\delta=\infty
\bigr)=0.
\end{equation}

For an arbitrary initial configuration with $u(X_0)>0$, convergence
$u(X_t)\to0$ would imply the existence of a rational $r\ge0$ such that
$u(X_s)<\delta$ for every $s\ge r$.
Lemma~\ref{lem:noncollision} ensures that $u(X_r)>0$ almost surely.
Conditional on $X_r$, the Markov property and
\eqref{eq:nocollapseintube} give probability zero to convergence while
remaining in $\{0<u<\delta\}$. Taking the countable union over rational
$r\ge0$ proves the claim.
\end{proof}

\section{Proofs for the global condition}\label{app:global}

This appendix proves the global results stated in Theorem~\ref{thm:global} and Corollary~\ref{cor:expo}. 

We begin by finding a bound to the action of each part of
the generator on the mean deficit $1-\rho$. The MLP contribution is
controlled by the constant $\lb$ from \eqref{eq:lbarmain} as shown by the following result.

\begin{lemma}\label{prop:mlpdiss}
Let $\kappa$ be as in Section~\ref{sec:setup}. Then
\begin{equation}\label{eq:cmlp}
\lb =- \underset{r \in [-1,1)}{\inf}\frac{b_\kappa (r)}{1-r}.
\end{equation}
Moreover
$\Lgen_{\mathrm{MLP}}(1-\rho)\le\lb(1-\rho)$ on $\Mman$.
\end{lemma}

\begin{proof}
Recall by the definition
$\lb:=(d-1)\kappa'(1)-(d-3)\kappa(1)$. 
We begin by proving that
$$\lb = -\underset{r \in [-1,1)}{\inf}\frac{b_\kappa (r)}{1-r}.$$
From \eqref{eq:bq},
$b_\kappa'(s)=-(d-1)\kappa(1)+\kappa'(s)(d-2+s^2)+2s\kappa(s)$, and
$b_\kappa'(1)=(d-1)\kappa'(1)-(d-3)\kappa(1)=\lb$. Differentiating the series expansion of \(\kappa\)
term wise as in Lemma~\ref{lem:mlpcov},
\[
b_\kappa'(s)=-(d-1)\kappa(1)+\sum_{n\ge0}k_n\bigl[ns^{n-1}(d-2+s^2)+2s^{n+1}\bigr].
\]
For $|s|\le1$, each bracket is at most its value $n(d-1)+2$ at $s=1$,
because $0<d-2+s^2\le d-1$ and $|s|^{n\pm1}\le1$. Since $k_n\ge0$, this
gives $b_\kappa'(s)\le b_\kappa'(1)=\lb$ on $[-1,1]$. As $b_\kappa(1)=0$,
\[
\frac{b_\kappa(r)}{1-r}=-\frac1{1-r}\int_r^1b_\kappa'(s)\,ds\ge-\lb
\qquad\text{for }r\in[-1,1),
\]
with equality in the limit $r\uparrow1$. The infimum in \eqref{eq:cmlp}
is therefore $-\lb$.\\
Lemma~\ref{lem:genoverlap} gives
$\Lgen_{\mathrm{MLP}}\rho_{ij}=b_\kappa(\rho_{ij})$. By
\eqref{eq:cmlp}, $b_\kappa(r)\ge -\lb(1-r)$ for every
$r\in[-1,1)$, and the same inequality holds at $r=1$ because
$b_\kappa(1)=0$. Since $1-\rho=N^{-2}\sum_{i,j}(1-\rho_{ij})$ and the
generator is linear,
\[
\Lgen_{\mathrm{MLP}}(1-\rho)
=-\frac1{N^2}\sum_{i,j}b_\kappa(\rho_{ij})
\le\frac{\lb}{N^2}\sum_{i,j}(1-\rho_{ij})
=\lb(1-\rho). \qedhere
\]
\end{proof}

\begin{proposition}\label{prop:hombound}
Let $d\ge3$. Then
$\Lgen_{\mathrm{hom}}(1-\rho)\le(d-1)d^{-1}L^2_{\mathrm{att}}(1-\rho)$
on $\Mman$.
\end{proposition}

\begin{proof}
We bound the negative part of the attention overlap drift. In
\eqref{eq:Lhom}, the term
$(1-\rho_{ij})(d-2-\rho_{ij})(s_i+s_j)$ is nonnegative because
$d\ge3$ and $\rho_{ij}\le1$. Discarding this term and using
$d-2+\rho_{ij}^2\le d-1$, together with Lemma~\ref{lem:lip} and
$\|X^i-X^j\|^2=2(1-\rho_{ij})$, gives
\[
-\Lgen_{\mathrm{hom}}\rho_{ij}
\le\frac{d-1}{2d}\delta_{ij}
\le\frac{d-1}{d}L^2_{\mathrm{att}}(1-\rho_{ij}).
\]
Since $1-\rho$ is linear in the overlaps, no quadratic-variation term
enters, and averaging this bound over the pairs gives the claim.
\end{proof}

\begin{proof}[Proof of Theorem~\ref{thm:global}]
By \eqref{eq:A} and the definition of $L_{\mathrm{att}}$ in
\eqref{eq:latt},
$(d-1)d^{-1}L^2_{\mathrm{att}}
=-2\lambda_{\mathrm{ATT}}\Exp_H\|H\|^2_{\mathrm{op}}$.
Combining Lemma~\ref{prop:mlpdiss} with Proposition~\ref{prop:hombound}
gives $\Lgen(1-\rho)\le-c(1-\rho)$ on $\Mman$. Since $1-\rho$ is smooth
and bounded on $\Mman$, Dynkin's formula and Gr\"onwall's inequality
yield $\Exp[1-\rho(X_t)]\le e^{-ct}(1-\rho(X_0))$, which proves
convergence in $L^1$ and, by Markov's inequality, in probability.

The same drift inequality makes $1-\rho(X_t)$ a nonnegative
supermartingale, so it converges almost surely to a finite limit. Fatou's
lemma and the expectation bound imply that this limit has expectation
zero. It therefore vanishes almost surely, which is almost sure
synchronization.
\end{proof}
\begin{proof}[Proof of Corollary~\ref{cor:expo}]

The global hypothesis gives $0\ge\lb$.
By \eqref{eq:ito}, $\lambda_{\mathrm{MLP}}<0$, and
$\lambda_{\mathrm{ATT}}\le0$ by \eqref{eq:A}, so their sum is negative.
Fix a pair with $u_{ij}(X_0)>0$. The convergence just proved for  Theorem~\ref{thm:global} gives
$M(X_t)\to0$ almost surely, since
$M(X)\le N^2(1-\rho(X))$. Lemma~\ref{lem:noncollision} keeps
$u_{ij}(X_t)>0$ at every finite time, so It\^o's formula gives
\[
\log u_{ij}(X_t)=\log u_{ij}(X_0)
+\int_0^t\Bigl[-\Lstar-\tfrac12\Sigma+\varepsilon_s\Bigr]ds+n_t,
\]
where $n$ is a continuous local martingale starting at zero.
The global bounds in the proof of Lemma~\ref{lem:noncollision} give
$\langle n\rangle_t\le Ct$, for a constant $C$ depending only on the
fixed model parameters. Lemma~\ref{lem:pairwise} gives
$|\varepsilon_s|\le CM(X_s)$ whenever $M(X_s)\le M_*$, so
$\varepsilon_s\to0$ almost surely.
The strong law for continuous local martingales gives $n_t/t\to0$,
and Ces\`aro convergence gives
$t^{-1}\int_0^t\varepsilon_s\,ds\to0$ almost surely. Dividing by $t$
and using Proposition~\ref{prop:closed}, we obtain
\[
\lim_{t\to\infty}\frac1t\log u_{ij}(X_t)
=-\Lstar-\tfrac12\Sigma
=2(\lambda_{\mathrm{MLP}}+\lambda_{\mathrm{ATT}}).
\]
For the stated range of $\gamma$, the logarithmic rate of
$e^{\gamma t}u_{ij}(X_t)$ is strictly negative, proving its convergence
to zero. Initially coincident pairs remain coincident because their
tokens solve the same equation with the same driving noises.
\end{proof}
\section{Assumptions of Theorem~\ref{thm:global}}\label{app:fail_glob}
In this section, we discuss when in practice the conditions of Theorem~\ref{thm:global} are not met. In particular, odd activation functions may lead to an antipodal clustering, as the following results show.

\begin{lemma}\label{rem:antipodal}
 Let $N=2$ and let the activation be odd with
$\sigma_b=\sigma_c=0$, so that $\kappa$ is odd by Lemma~\ref{lem:mlpcov}. Then $X_0^2=-X_0^1$ implies $X_t^2=-X_t^1$ for all $t\ge0$.
\end{lemma}
\begin{proof}
    
First, for every $x\in\Sph$,
\[
\Exp\|B_t(x)+B_t(-x)\|^2=2td\bigl(\kappa(1)+\kappa(-1)\bigr)=0,
\]
so $B_t(-x)=-B_t(x)$ almost surely. By continuity of the field, this holds
simultaneously for all $x$ and $t$ on an event of probability one.
Second, let $X=(y,-y)$. For the query $-y$ the logits are
$\langle H(-y),y\rangle=-\langle Hy,y\rangle$ and
$\langle H(-y),-y\rangle=\langle Hy,y\rangle$, so the two softmax weights
are exchanged, and $\Attn_\theta[X](-y)=-\Attn_\theta[X](y)$ for every
$\theta$. Since also $P_{-y}=P_y$, the radial drifts of the two tokens
coincide. Now let $y_t$ solve the equation for the first token of
\eqref{eq:hom} in which the second token is replaced by $-y_t$:
\begin{align*}
dy_t=&P_{y_t}\!\int_\Theta\Attn_\theta[(y_t,-y_t)](y_t)\,W(d\theta,dt)
+P_{y_t}\,dB_t(y_t)\\
-&\tfrac12y_t\Bigl[\int_\Theta\bigl\|P_{y_t}\Attn_\theta[(y_t,-y_t)](y_t)\bigr\|^2\rho_*(d\theta)
+(d-1)\kappa(1)\Bigr]dt,
\end{align*}
with $y_0=X_0^1$. Its coefficients are those of \eqref{eq:hom} composed
with the smooth map $y\mapsto(y,-y)$, so it has a unique strong solution.
By the two symmetries above, $(y_t,-y_t)$ solves \eqref{eq:hom}, and
pathwise uniqueness for \eqref{eq:hom} gives $X_t=(y_t,-y_t)$ for all
$t\ge0$. Hence $\rho_{12}(X_t)=-1$ for all times, consistently with the
vanishing at $\rho_{12}=-1$ of the MLP drift $b_\kappa(-1)$, of $q_\kappa(-1)$,
of \eqref{eq:Ghom} through its factor $1-\rho_{12}^2$, and of the bracket in
\eqref{eq:Lhom}, which becomes $2(d-1)(s_1+s_2)-(d-1)\delta_{12}=0$ since
$\delta_{12}=2(s_1+s_2)$. Homogenized attention thus preserves the antipodal
symmetry rather than breaking it, and by Lemma~\ref{lem:mlpcov} any bias,
$\sigma_b>0$ or $\sigma_c>0$, makes $\kappa(1)+\kappa(-1)$ strictly positive.
\end{proof}

\begin{lemma}\label{lem:endpoint}
If $-\lb>0$, and in particular under the assumption of
Theorem~\ref{thm:global}, then $\kappa(1)+\kappa(-1)>0$. Consequently, the
assumption of Theorem~\ref{thm:global} fails for every odd activation with
$\sigma_b=\sigma_c=0$.
\end{lemma}
 
\begin{proof}
Since $\lambda_{\mathrm{ATT}}\le0$, the assumption $c>0$ of
Theorem~\ref{thm:global} implies $-\lb>0$. By Lemma~\ref{prop:mlpdiss},
$-\lb$ is the infimum of $b_\kappa(r)/(1-r)$ over $r\in[-1,1)$, so evaluating
at $r=-1$ and using \eqref{eq:bq},
\[
0<-\lb\le\frac{b_\kappa(-1)}{2}=\frac{(d-1)\bigl(\kappa(1)+\kappa(-1)\bigr)}{2}.
\]
For an odd activation with $\sigma_b=\sigma_c=0$, $\kappa$ is odd by
Lemma~\ref{lem:mlpcov}, so $\kappa(1)+\kappa(-1)=0$.
\end{proof}
 
For $S\subseteq\{1,\dots,N\}$, let $F_S:\Mman\to\Mman$ change the sign of the
tokens in $S$, that is, $F_S(X)^i:=-X^i$ for $i\in S$ and $F_S(X)^i:=X^i$
otherwise. Then $\rho_{ij}(F_S(X))=-\rho_{ij}(X)$ when exactly one of $i,j$ lies
in $S$, and $\rho_{ij}(F_S(X))=\rho_{ij}(X)$ otherwise.
 
\begin{lemma}\label{lem:twoclusters}
Let $\sigma_V=0$, and let the activation be odd with $\sigma_b=\sigma_c=0$.
\begin{enumerate}
\item[(i)] For every $S\subseteq\{1,\dots,N\}$, if $X_t$ solves \eqref{eq:hom},
then $F_S(X_t)$ solves \eqref{eq:hom}, driven by the same noise, with initial
condition $F_S(X_0)$.
\item[(ii)] Suppose $\lambda_{\mathrm{MLP}}<0$. For every $\varepsilon\in(0,1)$
there exists $\delta>0$ such that, for every nonempty proper subset $S$ and every
$X_0$ with $\max_{i,j}u_{ij}(F_S(X_0))<\delta$, with probability at least
$1-\varepsilon$,
\[
u_{ij}(X_t)\to0\ \text{ if } i,j\in S \text{ or } i,j\notin S,
\qquad
u_{ij}(X_t)\to2\ \text{ if exactly one of } i,j \text{ lies in } S .
\]
In particular $\Prob_{X_0}\bigl(\max_{i,j}u_{ij}(X_t)\to0\bigr)\le\varepsilon$,
and the set of such $X_0$ is open in $\Mman$.
\end{enumerate}
\end{lemma}
 
\begin{proof}
(i) As in the proof of Lemma~\ref{rem:antipodal}, $\kappa$ is odd and
$B_t(-x)=-B_t(x)$ for all $x$ and $t$ on an event of probability one. For
$\sigma_V=0$, \eqref{eq:hom} decouples into
$dX^i_t=P_{X^i_t}\,dB_t(X^i_t)-\tfrac12(d-1)\kappa(1) X^i_t\,dt$, one equation for
each token, all driven by the same field. If $X^i_t$ solves it, then
\[
d(-X^i_t)=-P_{X^i_t}\,dB_t(X^i_t)+\tfrac12(d-1)\kappa(1) X^i_t\,dt
=P_{-X^i_t}\,dB_t(-X^i_t)-\tfrac12(d-1)\kappa(1)(-X^i_t)\,dt,
\]
because $P_{-x}=P_x$ and $B_t(-x)=-B_t(x)$. Hence $-X^i_t$ solves the same
equation, and so does $F_S(X_t)$.
 
(ii) Let $\delta$ be the radius given by Theorem~\ref{thm:main}(ii) for
$\varepsilon$, which applies since $\lambda_{\mathrm{MLP}}+\lambda_{\mathrm{ATT}}
=\lambda_{\mathrm{MLP}}<0$. By (i) and pathwise uniqueness, $Y_t:=F_S(X_t)$ is
the solution of \eqref{eq:hom} started at $F_S(X_0)$, so
$\max_{i,j}u_{ij}(Y_t)\to0$ with probability at least $1-\varepsilon$. On this
event, $u_{ij}(X_t)=u_{ij}(Y_t)\to0$ when $i$ and $j$ lie on the same side of
$S$, and $u_{ij}(X_t)=1+\rho_{ij}(Y_t)=2-u_{ij}(Y_t)\to2$ otherwise. Since $S$
is a nonempty proper subset, at least one pair lies across $S$, so
$\max_{i,j}u_{ij}(X_t)\to2$ on this event. The set of admissible $X_0$ is open
because $X\mapsto\max_{i,j}u_{ij}(F_S(X))$ is continuous.
\end{proof}

\section{Proofs for the Jacobian}\label{app:jacobian}

Throughout, $X_0=(x,\dots,x)\in\Diag$, so that $X_t=(x_t,\dots,x_t)\in\Diag$ for all
$t$, and $w_t:=J_tw_0=(w^1_t,\dots,w^N_t)$ for a fixed $w_0\in T_{X_0}\Mman$ independent
of the noise. All components $w^i_t$ lie in the same tangent space $T_{x_t}\Sph$,
and we write $\bar w_t:=N^{-1}\sum_iw^i_t$.

\emph{Idea of the proof.} We reduce both blocks of $J_t$ to single tangent vectors: the
common component of a longitudinal perturbation, and each component of a transverse one.
Lemma~\ref{lem:linnorm} computes the norm of a tangent vector driven by a linear equation
of a specific form. Lemma~\ref{lem:blocks} shows that both blocks have this form, and
identifies the constants $a,b$ for each of them. The norms of the two blocks then follow
from sums over a basis.

\begin{lemma}\label{lem:linnorm}
Let $a>0$ and $b\ge0$. Let $x_t\in\Sph$ and $z_t\in\Real^d$ be continuous
semimartingales with $\langle z_t,x_t\rangle=0$ for all $t$ and $z_0\neq0$, such that
\begin{equation}\label{eq:linz}
dz_t=-\bigl(z_tx_t^\top+x_tz_t^\top\bigr)\,dG_t+P_{x_t}\,dM_t-\tfrac12(d-1)a\,z_t\,dt+x_t\,\alpha_t\,dt,
\end{equation}
where $\alpha$ is a real process and $G,M$ are continuous local martingales in $\Real^d$ with
\[
d\langle G^k,G^l\rangle_t=a\,\delta_{kl}\,dt,\qquad
d\langle M^k,M^l\rangle_t=b\,\|z_t\|^2\,\delta_{kl}\,dt,\qquad
d\langle G^k,M^l\rangle_t=0 .
\]
Let $c:=(d-1)b-(d-3)a$ and $S:=4(a+b)$. Then there is a standard real Brownian motion
$\beta$ such that
\begin{equation}\label{eq:linearized-gbm}
\|z_t\|^2=\|z_0\|^2\exp\Bigl(\bigl(c-\tfrac12S\bigr)t+\sqrt S\,\beta_t\Bigr)\qquad\text{for all }t\ge0 .
\end{equation}
In particular, almost surely $t^{-1}\log\|z_t\|\to\frac12\bigl(c-\frac12S\bigr)$, and
$\Exp\|z_t\|^2=e^{ct}\|z_0\|^2$.
\end{lemma}

\begin{proof}
Let $Y_t:=\|z_t\|^2$, so that $dY=2\langle z,dz\rangle+\sum_kd\langle z^k\rangle$. Since
$\langle z,x\rangle=0$ and $\langle z,P_xu\rangle=\langle z,u\rangle$,
\[
2\langle z,dz\rangle=-(d-1)a\,Y\,dt+dN,\qquad dN:=-2Y\langle x,dG\rangle+2\langle z,dM\rangle .
\]
The martingale part of $dz$ is $-z\langle x,dG\rangle-x\langle z,dG\rangle+P_xdM$. Using
$\langle z,x\rangle=0$, $d\langle G,M\rangle=0$, $\|x\|=1$ and $\operatorname{Tr}P_x=d-1$,
\[
\sum_kd\langle z^k\rangle=\Bigl(\underbrace{aY}_{z\langle x,dG\rangle}+\underbrace{aY}_{x\langle z,dG\rangle}
+\underbrace{(d-1)bY}_{P_xdM}\Bigr)dt .
\]
Hence $dY=cY\,dt+dN$ with $d\langle N\rangle=4(a+b)Y^2dt=SY^2dt$.

Let $\tau:=\inf\{t:Y_t=0\}$. On $[0,\tau)$, It\^o's formula gives
\[
\log\frac{Y_t}{Y_0}=\Bigl(c-\tfrac12S\Bigr)t+L_t,\qquad L_t:=\int_0^tY_s^{-1}\,dN_s,\qquad \langle L\rangle_t=St .
\]
A continuous local martingale with bounded quadratic variation on a bounded interval has
a finite limit at its endpoint. So if $\tau<\infty$, then $\log Y_t$ would have a finite
limit as $t\uparrow\tau$, which contradicts $Y_\tau=0$. Hence $\tau=\infty$, and
$\beta:=S^{-1/2}L$ is a continuous local martingale with $\langle\beta\rangle_t=t$, that is,
a standard Brownian motion by L\'evy's characterization. This proves
\eqref{eq:linearized-gbm}. The almost sure limit follows from $\beta_t/t\to0$, and the
second moment from $\Exp\,e^{\sqrt S\beta_t-St/2}=1$.
\end{proof}

We now show that the Jacobian along $\Diag$ produces equations of this form. Let
\[
B^K(dt,y):=B(dt,y)+\int_\Theta Vy\,W(d\theta,dt),\qquad K(r):=\kappa(r)+\frac{\sigma_V^2}{d}\,r .
\]
This is the total noise acting on a token at $y$ when all tokens coincide. By
\eqref{eq:mlp_brownian_field}, Lemma~\ref{lem:secondmoments} and the independence of the two noises,
$B^K$ is a centered Gaussian field with covariance $K(\langle y,y'\rangle)\Idm\,dt$.

\begin{lemma}\label{lem:blocks}
Let $G_t:=\int_0^tB^K(ds,x_s)$.
\begin{enumerate}
\item[(i)] If $w_0=(v,\dots,v)$ is longitudinal, then $w_t=(v_t,\dots,v_t)$, and $z_t:=v_t$
satisfies the assumptions of Lemma~\ref{lem:linnorm} with
\[
a=K(1),\qquad b=K'(1)=\kappa'(1)+\frac{\sigma_V^2}{d},\qquad M_t=\int_0^t\partial_{z_s}B^K(ds,x_s).
\]
\item[(ii)] If $w_0$ is transverse, then $\bar w_t=0$, and each nonzero component
$z_t:=w^i_t$ satisfies the assumptions of Lemma~\ref{lem:linnorm} with
\[
a=K(1),\qquad b=\kappa'(1),\qquad M_t=\int_0^t\partial_{z_s}B(ds,x_s).
\]
\end{enumerate}
Here $\partial_z$ denotes the derivative of a field in the direction $z$. A component with
$w^i_0=0$ stays zero.
\end{lemma}

\begin{proof}
 Write the equation of the $i$-th token in
\eqref{eq:hom} as
\[
dX^i=P_{X^i}\!\int_\Theta V\tilde m_i\,W(d\theta,dt)+P_{X^i}B(dt,X^i)-\tfrac12\,c_i(X)\,X^i\,dt,
\qquad \tilde m_i=\sum_k\omega^i_kX^k,
\]
where $\omega^i_k=\omega^i_k(\theta,X)$ are the softmax weights and $c_i$ is the radial
coefficient. The Jacobian solves the It\^o equation obtained by differentiating these
coefficients along $X_t$ (Appendix~\ref{app:generator}). We compute these derivatives at
$X\in\Diag$, in the direction $w$, using $DP_x[u]=-(ux^\top+xu^\top)$. At $X\in\Diag$
we have $X^k=x$ and $\omega^i_k=1/N$ for every $\theta$, and $\sum_k\omega^i_k\equiv1$
gives $\sum_kD\omega^i_k[w]=0$. Hence
\begin{align*}
D\tilde m_i[w]&=\sum_k\omega^i_kw^k+\sum_kD\omega^i_k[w]\,x=\bar w,\\
D\bigl(P_{X^i}V\tilde m_i\bigr)[w]&=DP_x[w^i]\,Vx+P_xV\bar w,\\
D\bigl(P_{X^i}B(dt,X^i)\bigr)[w]&=DP_x[w^i]\,B(dt,x)+P_x\,\partial_{w^i}B(dt,x),\\
D\bigl(c_i(X)X^i\bigr)[w]&=c_i(X)\,w^i+\bigl(Dc_i[w]\bigr)\,x,\qquad c_i(X)=(d-1)K(1),
\end{align*}
where the last value follows from $\int_\Theta\|P_xVx\|^2\rho_*(d\theta)=(d-1)\sigma_V^2/d$
(Lemma~\ref{lem:secondmoments}). Since $Vx$ and $B(dt,x)$ add up to $B^K(dt,x)$, this gives
\begin{equation}\label{eq:component}
\begin{aligned}
dw^i_t={}&-\bigl(w^i_tx_t^\top+x_t(w^i_t)^\top\bigr)dG_t
+P_{x_t}\Bigl(\int_\Theta V\bar w_t\,W(d\theta,dt)+\partial_{w^i_t}B(dt,x_t)\Bigr)\\
&-\tfrac12(d-1)K(1)\,w^i_t\,dt+x_t\,\alpha^i_t\,dt,\qquad \alpha^i_t:=-\tfrac12Dc_i[w_t] .
\end{aligned}
\end{equation}

 By permutation equivariance, $\Phi_t(\sigma X)=\sigma\Phi_t(X)$
for every permutation $\sigma$ of the tokens. Since $\sigma X_0=X_0$, differentiating at $X_0$
gives $J_t\sigma=\sigma J_t$. Averaging over $\sigma$, $J_t$ commutes with the projection
$\Pi w:=(\bar w,\dots,\bar w)$ onto the longitudinal space. Hence $J_t$ maps longitudinal
vectors to longitudinal vectors, and transverse vectors ($\Pi w=0$) to transverse vectors.
\begin{itemize}
\item In case (i), $w^i_t=\bar w_t=v_t$, and the bracket in \eqref{eq:component} equals
$\int_\Theta Vv_t\,W(d\theta,dt)+\partial_{v_t}B(dt,x_t)=\partial_{v_t}B^K(dt,x_t)$.
\item In case (ii), $\bar w_t=0$, and the bracket equals $\partial_{w^i_t}B(dt,x_t)$.
\end{itemize}
In both cases \eqref{eq:component} is \eqref{eq:linz}, and $\langle w^i_t,x_t\rangle=0$
because $w^i_t\in T_{x_t}\Sph$. The equation is linear in $z$, so $z_0=0$ gives
$z\equiv0$.

 Let $\xi$ be a centered Gaussian field with covariance
$F(\langle y,y'\rangle)\Idm$, $F\in C^2$, and let $u,u'\in T_y\Sph$. Differentiating
$F(\langle y,y'\rangle)$ in $y$ along $u$ and in $y'$ along $u'$, and setting $y'=y$,
\[
\Exp\bigl[\partial_u\xi(y)\,\partial_{u'}\xi(y)^\top\bigr]=F'(1)\langle u,u'\rangle \Idm,
\qquad
\Exp\bigl[\xi(y)\,\partial_u\xi(y)^\top\bigr]=F'(1)\langle y,u\rangle \Idm=0 .
\]
With $\xi=B^K$ and $F=K$, this gives $d\langle G^k,G^l\rangle=K(1)\delta_{kl}dt$. In case (i)
it also gives $d\langle M^k,M^l\rangle=K'(1)\|z\|^2\delta_{kl}dt$ and $d\langle G,M\rangle=0$.
In case (ii), $\xi=B$ and $F=\kappa$ give $d\langle M^k,M^l\rangle=\kappa'(1)\|z\|^2\delta_{kl}dt$
and zero covariation of $M$ with the MLP part of $G$. The attention part of $G$ is
independent of $B$.
\end{proof}

The two blocks differ only through the attention term $V\bar w$, which moves the common
position of the tokens but cancels for transverse perturbations. It raises $b$ from
$\kappa'(1)$ to $\kappa'(1)+\sigma_V^2/d$ in the longitudinal block.

\begin{proof}[Proof of Theorem~\ref{thm:jacobian}]
\emph{Constants.} In the transverse block, $a=K(1)$ and $b=\kappa'(1)$, so by
\eqref{eq:constants}
\[
c_\perp=(d-1)\kappa'(1)-(d-3)K(1)=-\Lstar,\qquad S_\perp=4\bigl(K(1)+\kappa'(1)\bigr)=\Sigma,
\]
and the rate of Lemma~\ref{lem:linnorm} is
$\frac12(c_\perp-\frac12S_\perp)=-\frac12(\Lstar+\frac12\Sigma)=\lambda_{\mathrm{MLP}}+\lambda_{\mathrm{ATT}}$
by Proposition~\ref{prop:closed}. In the longitudinal block, $a=K(1)$ and
$b=\kappa'(1)+\sigma_V^2/d$, so
\[
c_\parallel=\lb+\frac{2\sigma_V^2}{d},\qquad
S_\parallel=4\bigl(\kappa(1)+\kappa'(1)\bigr)+\frac{8\sigma_V^2}{d},\qquad
\tfrac12\bigl(c_\parallel-\tfrac12S_\parallel\bigr)=\lambda_{\mathrm{MLP}}-\frac{\sigma_V^2}{d},
\]
using $2\lambda_{\mathrm{MLP}}=\lb-2(\kappa(1)+\kappa'(1))$
\eqref{eq:ito}. With $\sigma_V^2/d=-2\lambda_{\mathrm{ATT}}/(d-1)$, this gives
\[
c_\perp=\lb+\tfrac{2(d-3)}{d-1}\lambda_{\mathrm{ATT}},\qquad
c_\parallel=\lb-\tfrac{4}{d-1}\lambda_{\mathrm{ATT}},\qquad
\tfrac12\bigl(c_\parallel-\tfrac12S_\parallel\bigr)=\lambda_{\mathrm{MLP}}+\tfrac{2}{d-1}\lambda_{\mathrm{ATT}} .
\]

\emph{Quenched rates.} Let $(f_b)$ be an orthonormal basis of the transverse space at
$X_0$, of dimension $(N-1)(d-1)$. By Lemma~\ref{lem:blocks}(ii), $\|J_tf_b\|^2=\sum_i\|w^i_t\|^2$
(with $w_0=f_b$) is a finite sum of processes \eqref{eq:linearized-gbm}, at least one of them
nonzero, all with logarithmic rate $2(\lambda_{\mathrm{MLP}}+\lambda_{\mathrm{ATT}})$. Hence,
almost surely and simultaneously for all $b$,
$t^{-1}\log\|J^\perp_tf_b\|\to\lambda_{\mathrm{MLP}}+\lambda_{\mathrm{ATT}}$, and
\[
\max_b\|J^\perp_tf_b\|\le\|J^\perp_t\|\le\Bigl(\sum_b\|J^\perp_tf_b\|^2\Bigr)^{1/2}
\]
gives $\lambda(J^\perp)=\lambda_{\mathrm{MLP}}+\lambda_{\mathrm{ATT}}$. For the longitudinal
block, let $(e_a)$ be an orthonormal basis of $T_x\Sph$, and let
$\hat e_a:=N^{-1/2}(e_a,\dots,e_a)$, an orthonormal basis of the longitudinal space. By
Lemma~\ref{lem:blocks}(i), $\|J_t\hat e_a\|=\|v_t\|$ with $v_0=e_a$, and the same argument
gives $\lambda(J^\parallel)=\lambda_{\mathrm{MLP}}+\frac2{d-1}\lambda_{\mathrm{ATT}}$. By the permutation argument in the proof 
of Lemma~\ref{lem:blocks}, $J_t$ maps the orthogonal splitting at $X_0$ onto the one at
$X_t$, so $\|J_t\|=\max(\|J^\parallel_t\|,\|J^\perp_t\|)$, and
$\lambda(J)=\lambda(J^\parallel)$ since
$\lambda(J^\parallel)-\lambda(J^\perp)=-\frac{d-3}{d-1}\lambda_{\mathrm{ATT}}\ge0$. All limits
are constants, hence deterministic.

\emph{Annealed rates.} By Lemma~\ref{lem:linnorm},
$\Exp\|J^\perp_t\|_F^2=\sum_b\Exp\|J_tf_b\|^2=(N-1)(d-1)e^{c_\perp t}$ and
$\Exp\|J^\parallel_t\|_F^2=\sum_a\Exp\|J_t\hat e_a\|^2=(d-1)e^{c_\parallel t}$.
So $\bar\lambda(J^\perp)=c_\perp$ and $\bar\lambda(J^\parallel)=c_\parallel$. Since
$\|J_t\|_F^2=\|J^\parallel_t\|_F^2+\|J^\perp_t\|_F^2$ and
$c_\parallel-c_\perp=(d-1)\sigma_V^2/d=-2\lambda_{\mathrm{ATT}}\ge0$, we get
$\bar\lambda(J)=c_\parallel$.

\emph{Transposition.} The operator and Frobenius norms are invariant under transposition.
\end{proof}

\emph{Single directions.} For $w_0=w_0^\parallel+w_0^\perp$, block diagonality gives
$\|J_tw_0\|^2=\|J_tw_0^\parallel\|^2+\|J_tw_0^\perp\|^2$. By Lemmas~\ref{lem:linnorm}
and~\ref{lem:blocks}, the exponent of Definition~\ref{def:lyapunov} therefore equals
$\lambda(J^\parallel)$ if $w_0^\parallel\neq0$, and $\lambda(J^\perp)$ otherwise. The same
holds for the annealed rates.

\emph{Linearized separations.} For any $w_0$, the term $V\bar w$ in \eqref{eq:component}
cancels in a difference $z_t:=w^i_t-w^j_t$, which therefore satisfies the assumptions of
Lemma~\ref{lem:linnorm} as in Lemma~\ref{lem:blocks}(ii). Hence the linearized separation
of two tokens in Section~\ref{sec:main} has the geometric Brownian motion length used there.

\subsection{Rate of collapse}

The quenched transverse exponent also describes the nonlinear token
distances on the non-exit event of the local theorem. For a finite
initial separation the expansion \eqref{eq:pairexp} contains relative
errors of order $M(X_t)$, and on that event the configuration
synchronizes, so these errors tend to zero and their contribution to the
time-averaged logarithmic drift vanishes.

\begin{proposition}\label{prop:rate}
Assume $\lambda_{\mathrm{MLP}}+\lambda_{\mathrm{ATT}}<0$ and let $\tau$ be
the stopping time constructed in the proof of
Theorem~\ref{thm:main}(ii) in Appendix~\ref{app:local-clustering}. On
$\{\tau=\infty\}$, for every pair $i\ne j$ with $X_0^i\ne X_0^j$,
\[
\lim_{t\to\infty}\frac1t\log\|X_t^i-X_t^j\|
=\lambda_{\mathrm{MLP}}+\lambda_{\mathrm{ATT}}
\qquad\text{almost surely}.
\]
\end{proposition}

\begin{proof}
We compute the rate on $\{\tau=\infty\}$, where the proof of
Theorem~\ref{thm:main}(ii) gives $M(X_t)\to0$ and the construction of
$\tau$ ensures $M(X_t)<\delta$ for all times. Fix a pair $i\ne j$
with $u_{ij}(X_0)>0$. Since Lemma~\ref{lem:noncollision} keeps this
deficit positive at finite times, we can apply It\^o's formula to its
logarithm up to $\tau$. On the non-exit event,
Lemma~\ref{lem:pairwise} gives
\[
d\log u_{ij}(X_t)=\Bigl(\frac{\Lgen u_{ij}}{u_{ij}}-\frac12\frac{\Gamma(u_{ij},u_{ij})}{u_{ij}^2}\Bigr)dt+dn_t
=\Bigl(2(\lambda_{\mathrm{MLP}}+\lambda_{\mathrm{ATT}})+\varepsilon_t\Bigr)dt+dn_t,
\]
where $|\varepsilon_t|\le\tfrac32CM(X_t)$ and
$d\langle n\rangle_t=(\Sigma+O(M(X_t)))dt$. The convergence of
$M(X_t)$ to zero implies
$\frac1t\int_0^t\varepsilon_s\,ds\to0$ by Ces\`aro convergence.
Moreover,
$\langle n_{\cdot\wedge\tau}\rangle_t\le(\Sigma+C\delta)t$, so the
law of large numbers for continuous martingales gives
$n_{t\wedge\tau}/t\to0$ almost surely. Dividing the logarithmic identity
by time therefore yields
$\frac1t\log u_{ij}(X_t)\to2(\lambda_{\mathrm{MLP}}+\lambda_{\mathrm{ATT}})$
on $\{\tau=\infty\}$, and
$\|X^i_t-X^j_t\|=\sqrt{2u_{ij}(X_t)}$ gives the stated separation rate.
\end{proof}

\subsection{Vanishing gradients of an early shared block}\label{app:training}

We make precise the training statement of Section~\ref{sec:jacobian}.
Let $F:\Real^q\times\Sph\to\Sph$, $(\vartheta,y)\mapsto F_\vartheta(y)$,
be $C^1$, and let $X_s=(y,\dots,y)\in\Diag$ be the synchronized
configuration at depth $s>0$. The block replaces it by
$X_s(\vartheta):=(F_\vartheta(y),\dots,F_\vartheta(y))$, after which the
dynamics \eqref{eq:hom} continues from depth $s$. Write $J_{t,s}$ for the
derivative at $X_s(\vartheta)$ of the flow from depth $s$ to depth $t$,
and $\Pi^\parallel$ for the orthogonal projection onto the longitudinal
space at $X_t$.

\begin{proposition}\label{prop:training}
Fix $\vartheta$ and $\mathcal R\in C^1(\Mman)$, and set
$B:=D_\vartheta X_s(\vartheta)$. Then
\[
\nabla_\vartheta\mathcal R(X_t)
=B^\top\bigl(J_{t,s}^\parallel\bigr)^\top\Pi^\parallel\nabla\mathcal R(X_t),
\qquad
\|\nabla_\vartheta\mathcal R(X_t)\|
\le\|B\|\,\|J_{t,s}^\parallel\|\,\sup_\Mman\|\nabla\mathcal R\| ,
\]
and almost surely
\[
\limsup_{t\to\infty}\frac1t\log\|\nabla_\vartheta\mathcal R(X_t)\|
\le\lambda_{\mathrm{MLP}}+\frac{2}{d-1}\lambda_{\mathrm{ATT}} .
\]
In particular, if the right-hand side is negative, a gradient step
$\vartheta\mapsto\vartheta-\eta\nabla_\vartheta\mathcal R(X_t)$ with $\eta$
independent of $t$ changes $\vartheta$ by an exponentially small amount
as $t\to\infty$.
\end{proposition}

\begin{proof}
Since $X_s(\vartheta)\in\Diag$ for every $\vartheta$, the columns of $B$
are tangent to $\Diag$, that is, longitudinal. The Jacobian preserves the
longitudinal space along $\Diag$, so $J_{t,s}B=J_{t,s}^\parallel B$, and
the chain rule gives
$D_\vartheta\mathcal R(X_t)=D\mathcal R(X_t)\,J_{t,s}^\parallel B$.
Transposing, and using that $J_{t,s}^\parallel$ takes values in the
longitudinal space at $X_t$, yields the formula with $\Pi^\parallel$.
The bound follows from $\|B^\top\|=\|B\|$,
$\|(J^\parallel_{t,s})^\top\|=\|J^\parallel_{t,s}\|$ and
$\|\Pi^\parallel\|\le1$, and $\nabla\mathcal R$ is bounded because
$\Mman$ is compact. For the rate, the driving noises after depth $s$ are
independent of those up to $s$, so conditionally on the past the flow
from $s$ to $t$ is distributed as $\Phi_{t-s}$ started at the synchronized
point $X_s(\vartheta)$. Theorem~\ref{thm:jacobian} gives
$(t-s)^{-1}\log\|J^\parallel_{t,s}\|\to\lambda(J^\parallel)$ almost surely
for every fixed synchronized starting point, hence, integrating over the
starting point, almost surely. As $\|B\|$ does not depend on $t$, the
claim follows.
\end{proof}

\section{Literature summary on random dynamics and Lyapunov exponents} \label{s:random}

In this section we give a short, introductory, and incomplete overview of the literature about random dynamics, their long time behavior, and Lyapunov exponents to make more transparent how this theory is used in the paper for residual-stream dynamics of deep transformers.

The classical Markovian description through transition semigroups, generators and martingale problems (\cite{ethier_1986_markov}, \cite{meyn_2009_markov}) studies the long-time behavior of stochastic systems at the level of probability laws. A standard route to prove convergence to an invariant law is usually established through recurrence and mixing or coupling estimates. More recent approaches use Harris-type theorems that combine a Lyapunov condition with a minorization (Doeblin) condition to obtain uniqueness and quantitative convergence, see for instance \cite{hairer_2011_yet}. Asymptotic coupling and weak Harris theory extend this approach to Wasserstein-type distances, including situations with mutually singular transition laws \cite{hairer_2011_asymptotic}. See \cite{hairer_2018_ergodic}, \cite{hairer_2021_convergence} for a pedagogical introduction.

The random dynamical systems framework \cite{arnold_1998_random} complements the Markovian approach with a path-wise point of view. In the random dynamical systems formulation, the solution maps $\varphi_t(\omega,\cdot)$ form a \emph{cocycle} over a probability-preserving noise shift $\theta_t$, namely $\varphi_t$ satisfies a semigroup property which takes into account the non-autonomous nature of the driving noise. For white-noise systems like those considered in this paper, the associated Markov semigroup is recovered by averaging the solution map over observables, namely $P_t f(x)=\mathbb{E}[f(\varphi_t(\omega,x))]$. The cocycle property additionally retains how solutions from different initial conditions evolve under the same realization of the noise. This information is essential for synchronization and is not determined by the one-point transition semigroup alone.

This framework makes available tools from dynamical systems, including Lyapunov exponents, stable manifolds and random attractors \cite{arnold_1998_random,crauel_1994_attractors}. Invariant random set satisfy $\varphi_t(\omega,A(\omega))=A(\theta_t\omega)$, and attraction concerns approach to this evolving random set. Notice that, in particular, convergence of transition probabilities to an invariant law does not by itself imply that trajectories driven by the same noise approach one another. The random dynamical systems viewpoint therefore provides the natural setting for relating our Lyapunov exponents to path-wise clustering and synchronization.

For a stochastic flow $\varphi_t$, synchronization concerns the limit of the distance $d(\varphi_t(\omega,x),\varphi_t(\omega,y))\to0$ under the same noise realization, for different initial states $x$, $y$. In the random-attractor formulation of weak synchronization, the attractor is a single random point $a(\omega)$, measurable with respect to the past, which is invariant with respect to the flow and the underlying structure of the noise. More precisely, $\varphi_t(\omega,a(\omega))=a(\theta_t\omega)$. It turns out that in this case its law is invariant. Thus synchronization describes attraction to a moving random state, rather than convergence to a fixed spatial point or probability distribution \cite{baxendale1991,flandoli2017synchronization}.

For a differentiable stochastic flow $\varphi_t$, Lyapunov exponents describe the asymptotic exponential growth or decay of infinitesimal perturbations along a trajectory, through the limits
\[
  \lambda(\omega,x;v)
    =\lim_{t\to\infty}\frac{1}{t}\log\frac{\|D_x\varphi_t(\omega,x)v\|}{\|v\|},
\]
whenever these exist, with positive and negative values corresponding respectively to exponential amplification and contraction
\cite{arnold_1998_random}. Under suitable differentiability and integrability assumptions, a negative top Lyapunov exponent yields local asymptotic stability. Promoting this to global synchronization requires additional assumptions, such as suitable
accessibility or transitivity properties of the two-point motion \cite{baxendale1991,flandoli2017synchronization}.
In contrast, a positive exponent describes infinitesimal instability but, in general, does not preclude convergence in distribution. For example \cite{baxendale_1988_large} prove ergodicity of the two-point motion off the diagonal under positivity and suitable non-degeneracy assumptions. The zero Lyapunov exponent is inconclusive, for example in this case \cite{cranston2016weak} establish weak synchronization in certain critical isotropic flows. Consequently, neither uniqueness nor the rate of convergence to equilibrium
is determined by the sign of a Lyapunov exponent alone.

Turning to the specific setting of our work, we give explicit versions of these stability mechanisms for an interacting stochastic dynamics. Token clustering is attraction of one configuration to the synchronization manifold $\Delta_N$, and need not imply synchronization of two different configurations under the same noise. Along $\Delta_N$, infinitesimal perturbations have two distinct components: longitudinal perturbations move all tokens together, while transverse perturbations separate them. This behaviour is captured by the top Lyapunov exponents of the linearised flow along $\Delta_N$: the longitudinal exponent $\lambda(J^\parallel)$ and the transverse exponent $\lambda(J^\perp)$. The exponent $\lambda(J^\perp)$ measures the local stability of token synchronization, whereas $\lambda(J^\parallel)$ measures sensitivity of the common representation to perturbations. In particular, antipodal invariant configurations illustrate why a negative transverse exponent alone does not ensure global clustering. The case $\lambda(J^\perp)<0<\lambda(J^\parallel)$ allows token differences to contract while perturbations of the common representation grow. Mixing along the diagonal holds regardless of the Lyapunov signs; those signs describe its stability to perturbations.

\section{Numerical Experiments}
\subsection{Quenched vs Annealed rates and Training}
\label{app:cifar10}
We use \eqref{eq:discrete_transformer} with $L=d=m=64$,
$\sqrt{\Delta t}=0.25$, $\sigma_H=1$, and $\sigma_V=0.1$.
Each image gives $64$ non-overlapping $4\times4$ patch tokens.
We prepend a class token CLS, add learned positional embeddings, and
normalize the $N=65$ tokens onto $\Sph$. A linear classifier reads
$\sqrt d\,X_L^{\mathrm{CLS}}$. The MLP is
$G_\ell^m(y)=W_2\,\mathrm{GELU}(W_1y+b)+c$.
The entries of $W_1,b,W_2,c$ are independent centered Gaussians
with standard deviations $\sigma_{\mathrm{in}}/\sqrt d$, $\sigma_b$,
$\sigma_{\mathrm{out}}/\sqrt m$, and $\sigma_c$, respectively.
These are the only hyperparameters that vary across configurations.

\begin{table}[h]
\centering
\caption{MLP initialization scales.}
\label{tab:cifar10_configs}
\begin{tabular}{ccccc}
\hline
Configuration & $\sigma_{\mathrm{in}}$ & $\sigma_b$
& $\sigma_{\mathrm{out}}$ & $\sigma_c$ \\
\hline
1 & $6.3226$ & $0.1241$ & $0.0983$ & $0.0071$ \\
2 & $6.1263$ & $0.2315$ & $0.7373$ & $0.0530$ \\
3 & $6.1031$ & $0.2408$ & $1.9662$ & $0.1414$ \\
\hline
\end{tabular}
\end{table}

To estimate the rates we take $X_0=(e_1,\ldots,e_1)\in\Diag$ and
$w_0^\parallel=N^{-1/2}(e_2,\ldots,e_2)$. Each block preserves
$\Diag$, so the perturbation remains parallel. Conditional on the
preceding blocks, independence and rotational invariance of the
weights give the ratio of the perturbation norms after and before
each block the law of $\|J_{\Delta t}w_0^\parallel\|$, where
$J_{\Delta t}$ is the Jacobian of one block at $X_0$. Hence
$\|J_Tw_0^\parallel\|$ has the law of a product of $L$ independent
copies of $\|J_{\Delta t}w_0^\parallel\|$. The per-layer annealed
and quenched rates are therefore
$\log\Exp[\|J_{\Delta t}w_0^\parallel\|^2]$ and
$\Exp[\log\|J_{\Delta t}w_0^\parallel\|]$, respectively.
We estimate the expectations using $2^{23}$ samples per configuration.

For training, we use a fixed $45\,000/5\,000$ training/validation split
of CIFAR-10 and random horizontal flips. We train
for $20$ epochs with batch size $256$, AdamW with zero weight decay,
and a cosine learning rate starting at $10^{-4}$ with a floor of
$10^{-5}$. For each of five paired seeds, configurations share the
underlying initialization draws, batch order, and flips.

\subsection{Longitudinal quenched rate and trainability}
\label{app:tanh-sweep}
For this experiment we use \eqref{eq:discrete_transformer} with $L=16$, $d=m=64$,
$\sqrt{\Delta t}=0.25$, $\sigma_H=1$, and $\varphi=\tanh$. The task is the same as the one described in Appendix \ref{app:cifar10}. In \eqref{eq:finite_mlp}, the entries of
$U_\ell/\sqrt d$, $b_\ell$, $A_\ell/\sqrt m$, and $c_\ell$ are independent
centered Gaussians with standard deviations $\sigma_{\mathrm{in}}/\sqrt d$,
$\sigma_b$, $\sigma_{\mathrm{out}}/\sqrt m$, and $\sigma_c$, respectively.

We compute $\hat\lambda_\parallel$ at $X_0=(e_1,\ldots,e_1)\in\Diag$
with $w_0^\parallel=N^{-1/2}(e_2,\ldots,e_2)$ for the realization used
in training. We generate $80$ configurations of
$(\sigma_V,\sigma_{\mathrm{in}},\sigma_b,\sigma_{\mathrm{out}},\sigma_c)$
such that the corresponding values of $\hat\lambda_\parallel$ span
the interval $[-1.52,0.51]$.
For training, we follow the same procedure as in Appendix \ref{app:cifar10}.
\end{document}

%% file: math_commands.tex
\usepackage{amsmath,amsfonts,bm}

\def\eqref#1{equation~\ref{#1}}
\def\1{\bm{1}}

\DeclareMathAlphabet{\mathsfit}{\encodingdefault}{\sfdefault}{m}{sl}
\SetMathAlphabet{\mathsfit}{bold}{\encodingdefault}{\sfdefault}{bx}{n}

\newcommand{\R}{\mathbb{R}}